\documentclass[11pt,letterpaper]{article}
\usepackage[margin=1in]{geometry}
\usepackage[T1]{fontenc}
\usepackage[utf8]{inputenc}
\usepackage{amsmath,amssymb,mathtools}
\usepackage{newtxtext}
\usepackage[varvw]{newtxmath}

\usepackage{microtype}
\usepackage{graphicx,booktabs,array}
\usepackage[font=small,labelsep=period]{caption}
\usepackage[authoryear,round,sort&compress]{natbib}
\usepackage{xcolor,xurl}
\definecolor{link}{rgb}{0,0.15,0.5}
\usepackage[colorlinks=true,allcolors=link]{hyperref}
\hypersetup{
  pdftitle={Session Identity Is Not Longitudinal Identity: Auditing and Calibrating EEG Foundation Models Across Years},
  pdfauthor={Nishant Bhargava}
}

\newcommand{\R}{\mathbb{R}}
\newcommand{\tr}{\operatorname{tr}}
\newcommand{\norm}[1]{\left\lVert #1 \right\rVert}
\newcommand{\tabnote}[1]{\par\vspace{3pt}\parbox{\textwidth}{\footnotesize #1}}

\title{Session Identity Is Not Longitudinal Identity:\\ Auditing and Calibrating EEG Foundation Models Across Years}
\author{Nishant Bhargava\\ Purdue University\\ \texttt{bharga57@purdue.edu}}
\date{}

\begin{document}
\maketitle

\begin{abstract}
Frozen EEG foundation models can identify people almost perfectly when the gallery and probe come from the same recording, and this is often read as evidence of a stable personal signature. Windows from one recording, however, also share cap placement, electrode impedance, and session state. We test four foundation models (UBM, LaBraM, CBraMod, and REVE) on 307 adults from three public datasets who were recorded again one month to five years later. For UBM, the equal error rate rises from 0.3\% within a recording to 12.2\% after five years. Removing 20 directions of same-day variation, estimated from other people, lowers it to 5.8\%, and averaging the scores with those of classical phase coherency lowers it to 3.7\%. Six of eight hypotheses fixed in advance were confirmed on the third dataset. The models also share a before-versus-after direction: fitted in one laboratory, it orders the start and end of a session in 29 new people from another laboratory with 85.8\% accuracy (chance 50\%). Accuracy within a single recording should not be taken as evidence of lasting identity.
\end{abstract}

\section{Introduction}
\label{sec:intro}

\begin{figure}[t]
  \centering
  \includegraphics[width=\textwidth]{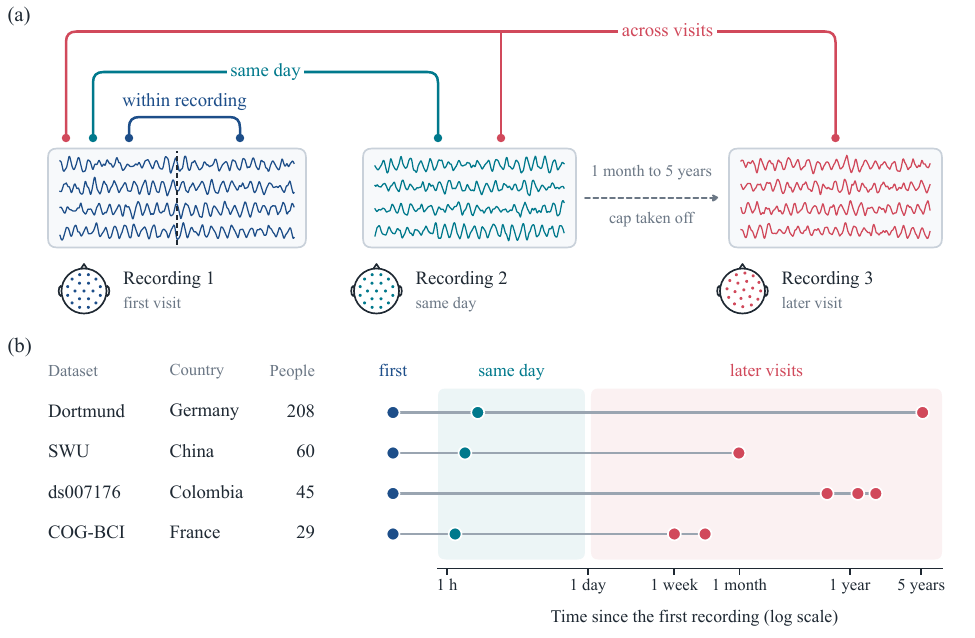}
  \caption{Study design. (a)~The three comparisons. Within a recording, both halves share one cap placement. Across visits, recordings from different visits are compared, so the cap has been taken off and put on again. For Dortmund, the sources do not say whether the cap stayed on between the two same-day recordings. Traces are illustrative. (b)~When each dataset was recorded, relative to the first recording. In \texttt{ds007176}, 39 of the 45 people returned at least once. COG-BCI is used only for the within-visit clock.}
  \label{fig:overview}
\end{figure}

Self-supervised EEG foundation models have scaled rapidly to over 100{,}000 hours of human brain recordings \citep{jiang2024labram,wang2025cbramod,elouahidi2025reve,banville2026ubm}, alongside standardized multi-task benchmarks \citep{banville2026neuralbench} and critical audits of what pretraining contributes beyond architecture \citep{mayelasserre2026promises}. Across several 2026 diagnostic studies, frozen EEG foundation-model embeddings have been shown to separate participants linearly at 80--100\% accuracy inside a single session \citep{lin2026identitytrap,tai2026stillleaking,deng2026deft,marty2026neurogpt}. Those studies target distinct mechanisms---for instance, \citet{lin2026identitytrap} warn that clinical accuracy can exploit subject-identity shortcuts (a concern regardless of whether identity reflects the recording session or the person), and \citet{tai2026stillleaking} audits cross-encoder attribute transfer and enrolled-subject linkage. More broadly, however, near-ceiling within-recording subject classification is frequently read as evidence of persistent personal identity, leaving open how much of that signal survives when a participant returns on a different day (Figure~\ref{fig:overview}a).

Within a single session, windows separated by seconds or minutes share identical electrode micro-placements, gel impedances, amplifier baselines, muscle tone, and circadian arousal; frozen EEG encoders readily absorb acquisition-level context \citep{zare2026negativecontrol}. Classical EEG biometrics work has long emphasized that session separation---not within-recording discrimination---is the true test of persistence \citep{maiorana2018tifs,zhang2021brainsci,dasilvacastanheira2021meg,fallahi2025peers}. Most closely related to our baseline, \citet{goldstein2026fingerprints} evaluated training-free phase and complex coherency fingerprinting on two cohorts that overlap ours---RestCog/SWU ($N=60$, $\sim$1~month) and Dortmund ($N=206$, $\sim$5~years)---demonstrating persistent sensor-level phase identification over years; \citet{politanskaia2026cerebralcortex} and \citet{park2026frontiers} mapped 5-year univariate spectral reliability on Dortmund, while \citet{gebregergis2026reliability} showed that test-retest reliability and disease sensitivity are dissociable properties of frozen EEG foundation-model representations.

Building directly on that foundation, our contribution is fivefold: (1) we audit four frozen EEG foundation models---including Meta's Universal Brain Model \citep[UBM v0.1, released December 9, 2026;][]{banville2026ubm}---across months and years under matched open-set EER, closed-set Rank-1, and 8-s window-probe protocols, using a training-free complex phase coherency baseline ($77.6\%$ plain on Dortmund EC) as our classical anchor; (2) we diagnose why naive within-recording whitening appears to degrade high-dimensional embeddings (an unnecessary PCA bottleneck) and compare ambient-space whitening against 20-D same-day Nuisance Attribute Projection (NAP) and unsupervised top-component removal; (3) we test whether neural embeddings and classical phase coherency are complementary via zero-parameter 50/50 score fusion and run per-person error forensics; (4) we test eight directional hypotheses under a locally frozen pre-analysis protocol on an untouched third cohort (\texttt{ds007176}, $N=45$), alongside pretrained-vs.-random-weight controls \citep[paralleling][on decoding]{mayelasserre2026promises} and preprocessing hygiene checks; and (5) we ask what one component of the session state is, by testing under pre-set rules whether a before-versus-after direction learned in one laboratory orders the recordings of strangers in two others, and whether it distorts task-decoding benchmarks.
\section{Methods}
\label{sec:methods}

\subsection{Datasets}
\label{sec:cohorts}

We evaluated three public BIDS resting-state EEG cohorts spanning three countries, two power-line frequencies, two online references, and retest intervals from 90~minutes to 5.2~years (Table~\ref{tab:cohorts}). None appears in the released v0.1 pretraining manifests of Meta's UBM \citep{banville2026ubm}; Dortmund is used in NeuralBench-EEG solely for Session-1 age and sex benchmarks with Session~2 excluded \citep{banville2026neuralbench}.

\begin{table}[t]
  \centering
  \caption{Three independent longitudinal EEG cohorts. All recordings are from healthy adults. Because closed-set gallery sizes differ ($G=52$, $15$, and $\approx 10$), cross-cohort comparisons lead with open-set EER. On \texttt{ds007176}, Design~A evaluates all 39 multi-visit participants; Design~C tracks the 24 participants with complete Visits~V0--V3 at fixed gallery size 12; 6 single-visit participants contribute strictly inside training folds for unsupervised variance estimation.}
  \label{tab:cohorts}
  \small
  \resizebox{\textwidth}{!}{%
  \begin{tabular}{@{}lccccccc@{}}
    \toprule
    Cohort (OpenNeuro ID) & Site / Online Ref & Mains & EEG Ch. & Multi-Visit $N$ & Age (yr) & Retest Cadence & Eval Gallery \\
    \midrule
    Dortmund Vital (\texttt{ds005385}) & Germany / FCz & 50 Hz & 64 & 208 (62.5\% F) & 20--70 ($47.0 \pm 13.7$) & 2 h; mean 5.17 yr & 52 (4-fold $\times$ 5) \\
    Southwest Univ. (\texttt{ds004148}) & China / FCz & 50 Hz & 61\textsuperscript{a} & 60 (53.3\% F) & 18--28 ($20.0 \pm 1.9$) & 90 min; $\sim$30 d & 15 (4-fold $\times$ 5) \\
    Henao Holdout (\texttt{ds007176})\textsuperscript{b} & Colombia / M2 & 60 Hz & 58\textsuperscript{c} & 39 (A) / 24 (C) & Healthy adults & $\sim$7, $\sim$14, $\sim$21 mo & $\approx$10 (A) / 12 (C) \\
    \bottomrule
  \end{tabular}%
  }
  \tabnote{\textsuperscript{a}61 common scalp channels retained across sessions.\quad
    \textsuperscript{b}Raw OpenNeuro v1.0.2 contains 45 participants (6 single-visit, 39 multi-visit; up to 4 visits per participant drawn from session labels V0--V4); locally frozen protocol SHA-256 \texttt{0ae64a7b...}.\quad
    \textsuperscript{c}58 scalp channels after removing HEO/VEO ocular channels; right-mastoid (M2) reference.}
\end{table}

\paragraph{Dortmund Vital Study (\texttt{ds005385}, v1.0.3).} Collected by \citet{getzmann2024dortmund}, this lifespan cohort provides 64-channel resting EEG (BrainAmp DC, 1000~Hz, FCz reference, 50~Hz mains) from 208 adults who returned after an average of 5.17~years (130 female [62.5\%], 78 male; baseline age 20--70). Each visit contains four 3-minute resting blocks: eyes-closed (EC) and eyes-open (EO) recorded before (\texttt{pre}) and after (\texttt{post}) a 2-hour cognitive battery. An important cohort-level caveat affects interpreting Dortmund's 5-year shift as pure biological aging: a linear classifier trained on Visit~1 vs.\ Visit~2 separates unseen strangers' recordings by visit at $79.7\%$ on Connectivity (CAR), $77.5\%$ on UBM-Base (\texttt{\_pc}), and $73.7\%$ on Phase Coherency (Appendix Figure~\ref{fig:supp_diag}a), compared with $57$--$62\%$ on 1-month SWU. Given Dortmund's baseline age spread ($\text{SD}=13.71$~yr) and $5.17$-yr interval ($d'=0.38$), even a noiseless oracle given exact scalar chronological age achieves at most $58.2\%$ empirically on this sample ($57.5\%$ under a Gaussian approximation). Thus, Dortmund's multi-year shift likely combines equipment, protocol, or lab-habituation drift alongside aging.

\paragraph{Southwest University (\texttt{ds004148}).} Collected by \citet{wang2022swu}, this cohort records 60 young adults (32 female, age 18--28; 61 common scalp channels, 500~Hz, FCz reference, 50~Hz mains) across three sessions (0~min, 90~min same-day, and $\sim$30~days later) during EC rest, EO rest, and three active tasks (Memory, Music, and Mental Arithmetic).

\paragraph{Holdout cohort (\texttt{ds007176}, v1.0.2).} Collected by \citet{henaoisaza2026ds007176} in Colombia (58 scalp channels after dropping HEO/VEO, right-mastoid reference, 60~Hz mains, EC and EO, no same-day repeats), this dataset is summarized in its companion paper and NEMAR mirror as 43 adults across four sessions. In the raw OpenNeuro v1.0.2 BIDS release used here, 45 participants have raw EEG recordings, with each individual completing \emph{up to four visits} drawn from five study-wave labels (\texttt{ses-V0}--\texttt{ses-V4}, spaced $\sim$7.2~months apart): 24 complete \texttt{V0--V3}, 5 \texttt{V0,V1,V2,V4}, 5 \texttt{V0,V1,V2}, 3 \texttt{V0,V1,V3}, 2 \texttt{V0,V1}, and 6 \texttt{V0}-only (yielding 39 multi-visit participants for Design~A and 24 complete-visit participants for Design~C). We executed the holdout audit in a strict four-step order: (1) inspect public BIDS text metadata only (\texttt{participants.tsv}, \texttt{README.md}, JSON/TSV/header files; no EEG signals downloaded and \texttt{derivatives/} untouched); (2) edit the protocol to reflect the observed visit counts ($24$ complete \texttt{V0--V3}, no same-day repeats); (3) freeze and hash \texttt{PRE\_REGISTRATION.md} locally on 10~December~2026 (06:35~UTC, SHA-256 \nolinkurl{0ae64a7b3271ac2e029fad6fd890a492fe6cbcf8e2486d185af8ba272d164678}, saved in \texttt{logs/v3\_prereg\_hash.txt}; note that this hash was timestamped locally rather than posted publicly beforehand); and (4) download and analyze the \texttt{ds007176} EEG waveforms (Appendix~\ref{app:prereg}).

\paragraph{COG-BCI.} A fourth public dataset is used only for the within-visit clock (Section~\ref{sec:res_clock}) and for none of the identity results. COG-BCI \citep{hinss2023cogbci} recorded 29 adults (11 female, mean age 23.9) in Toulouse, France, in three sessions one week apart (64 electrodes, 500~Hz, 50~Hz mains). One minute of rest per eye state was recorded before and after 65--80 minutes of tasks given in pseudorandom, documented order. All 29 participants and 87 sessions were usable. The extended pretraining configuration shipped with the \texttt{universal-brain} package lists a preprocessed copy of COG-BCI participants 1--15, so we also report participants 16--29 separately; we did not audit the pretraining lists of the other models for this dataset.

\subsection{Preprocessing, models, and baselines}
\label{sec:models}

All recordings were converted to microvolts, resampled to 200~Hz, notch-filtered at local mains frequencies (50 or 60~Hz), and segmented into non-overlapping 8-second windows. For within-recording evaluation, each recording was split chronologically into its first and second halves (\texttt{h0} vs.\ \texttt{h1}) to preclude overlap leakage. Baseline preprocessing used a $0.1$--$75$~Hz bandpass matching UBM's native extractor. Because REVE \citep{elouahidi2025reve} was pretrained at $0.5$--$99.5$~Hz and CBraMod \citep{wang2025cbramod} at $0.3$--$75$~Hz, we ran a full $2 \times 2$ filter factorization on REVE ($\{0.1, 0.5\} \times \{75, 99.5\}$~Hz, plus a 100~Hz harmonic notch on SWU), a $0.1$ vs.\ $0.3$~Hz ablation on CBraMod, and an exploratory $0.1 \rightarrow 0.5$~Hz fairness sweep across UBM, LaBraM, and all classical features on all three cohorts.

\paragraph{Foundation models and random-weight controls.} We evaluated zero-shot frozen embeddings from four public checkpoints: Meta UBM v0.1 \citep{banville2026ubm} (\texttt{universal-brain} package / Hugging Face \texttt{facebook/universal-brain-\{tiny,small,base\}}, released December~9, 2026 and downloaded December~9--10, 2026; Tiny $d=192$ [5.3M encoder params], Small $d=384$ [21M], Base $d=768$ [85M encoder / 130.4M total]); LaBraM-Base \citep{jiang2024labram} (\texttt{braindecode/labram-pretrained}, $d=200$, 12 layers); CBraMod \citep{wang2025cbramod} (\texttt{braindecode/cbramod-pretrained}, $d=200$, 12 criss-cross layers); and REVE-Base \citep{elouahidi2025reve} (\texttt{brain-bzh/reve-base}, $d=512$, 22 layers, 4D positional embeddings). For every encoder we extracted both \emph{per-electrode pooling} (\texttt{\_pc}, concatenating time-averaged channel tokens in $\R^{C \cdot d}$) and \emph{channel-averaged pooling} (\texttt{\_mean}, $\R^{d}$). Following the frozen random-weight control design used for decoding by \citet{mayelasserre2026promises}, we also ran freshly initialized \emph{random-weight twins} of identical architecture (UBM-Base and LaBraM) through the exact same pipeline.

\paragraph{Classical baselines.} Directly on the microvolt windows (native reference and Common Average Reference, CAR), we extracted three training-free baselines: Band Power (log of unwindowed FFT power averaged across windows in five bands: $\delta$ [1--4~Hz], $\theta$ [4--8~Hz], $\alpha$ [8--13~Hz], $\beta$ [13--30~Hz], and $\gamma$ [30--45~Hz] per channel), Multi-Band Connectivity (stacked vectorized Fisher-$z$ inter-channel correlation matrices across those five frequency bands plus broadband 1--45~Hz), and Complex Phase Coherency (\texttt{coh\_complex}, real and imaginary single Hann-windowed FFT coherency in $\alpha$ [8--13~Hz] and $\beta$ [13--30~Hz], capturing the phase-coupled geometry studied by \citealt{goldstein2026fingerprints}).

\subsection{Evaluation, calibration, and statistics}
\label{sec:geometry}

Every identification and verification score used strictly \emph{subject-disjoint} splits (4 folds $\times$ 5 repeats = 20 splits): all normalization, subspace, whitening, and score-standardization parameters were estimated solely from training-fold participants ($75\%$) and applied out-of-sample to held-out gallery participants ($25\%$). Because closed-set Rank-1 depends directly on gallery size ($G=52$ on Dortmund, $15$ on SWU, $\approx 10$ on \texttt{ds007176}), we lead cross-cohort comparisons with gallery-size-invariant open-set Equal Error Rate (EER), alongside Rank-1, Rank-5, ROC-AUC, and TAR@1\%FAR. To directly replicate 2026 diagnostic audits \citep{lin2026identitytrap,deng2026deft}, we also trained regularized multi-class linear subject classifiers on single 8-s Visit-1 windows from all $N$ participants and evaluated held-out windows inside the same recording, same day, and later visit.

\paragraph{WCCN and nuisance attribute projection.} High-dimensional per-electrode features ($D$ up to $49{,}152$) vastly exceed training sample size ($n \le 156$). Preceding Within-Class Covariance Normalization \citep[WCCN;][]{hatch2006wccn} with a 100-component PCA bottleneck discards informative person-specific directions outside the top-100 span. Instead, using standard thin-SVD linear algebra, let $Z \in \R^{M \times D}$ collect $M$ centered training-fold nuisance-difference vectors (within-recording half differences, same-day \texttt{pre}--\texttt{post} differences, or cross-visit differences), with empirical covariance $S_W = \frac{1}{M} Z^\top Z$ and shrunk covariance
\begin{equation}
  \Sigma_\alpha = (1 - \alpha)\, S_W + \alpha\,\bar{\lambda}\, I_D, \qquad \bar{\lambda} = \frac{\tr(S_W)}{D}.
  \label{eq:regcov}
\end{equation}
From the thin SVD $Z/\sqrt{M} = Q \operatorname{diag}(\sigma_1,\dots,\sigma_r) V^\top$ ($r \le M$), applying $\Sigma_\alpha^{-1/2}$ directly in ambient space in $O(rD)$ time preserves the full $(D-r)$-dimensional orthogonal complement without forming a $D \times D$ matrix:
\begin{equation}
  \Sigma_\alpha^{-1/2} x
  = c_0\, x + V \operatorname{diag}\!\left( \frac{1}{\sqrt{(1-\alpha)\sigma_j^2 + \alpha\bar{\lambda}}} - c_0 \right) V^\top x,
  \qquad c_0 = \frac{1}{\sqrt{\alpha\bar{\lambda}}},
  \label{eq:ambwccn}
\end{equation}
using fixed $\alpha = 0.1$ in primary tests (varying by $\le 0.4$ points on per-electrode UBM across $\alpha \in [0.01, 0.25]$, Oracle Approximating Shrinkage \citep{chen2010oas}, and inner CV, with larger sensitivity on compact features such as Band Power and REVE \texttt{\_mean}, up to $-3.4$ pts under OAS). In the sharp low-rank limit, Nuisance Attribute Projection \citep[NAP;][]{solomonoff2005nap} orthogonally removes the top $m=20$ right singular nuisance vectors $V_{20} \in \R^{D \times 20}$:
\begin{equation}
  \tilde{x} = \frac{(I_D - V_{20} V_{20}^\top)\, x}{\norm{(I_D - V_{20} V_{20}^\top)\, x}_2}.
  \label{eq:nap}
\end{equation}
We benchmark NAP against unsupervised All-but-the-Top \citep[\texttt{pca20};][]{mu2018allbutthetop}, which deletes the top 20 recording principal components without session labels, and a 20-D random subspace control. Subspace alignment is quantified via unseen 5-year drift variance captured, $E_{5\text{yr}}(V_{20}) = \norm{Z_{\text{test},5\text{yr}} V_{20}}_F^2 / \norm{Z_{\text{test},5\text{yr}}}_F^2$, and Grassmannian overlap $\mathcal{O}(V_A, V_B) = \frac{1}{20}\norm{V_A^\top V_B}_F^2$.

\paragraph{Score fusion and inference.} Using only training-fold impostor means and standard deviations $(\mu_k, \sigma_k)$---with zero tuned mixing weights---we average standardized UBM (\texttt{\_pc}) and Phase Coherency (CAR) cosine similarity matrices:
\begin{equation}
  s_{\text{fuse}}(p, g) = \frac{1}{2}\left(\frac{s_{\text{UBM}}(p, g) - \mu_{\text{UBM}}}{\sigma_{\text{UBM}}} + \frac{s_{\text{Coh}}(p, g) - \mu_{\text{Coh}}}{\sigma_{\text{Coh}}}\right).
  \label{eq:fusion}
\end{equation}
All paired comparisons operate strictly at the \emph{participant level} ($N=208, 60, 39,$ or $24$) via two-sided sign-flip permutation tests (10{,}000 permutations, Phipson--Smyth exact correction $p=(b+1)/(B+1)$; \citealt{phipson2010permutation}) and 95\% participant-level bootstrap CIs. All eight primary EC hypotheses on \texttt{ds007176} are controlled as one family via Holm--Bonferroni correction at $\alpha = 0.05$ \citep{holm1979simple}.

\paragraph{Within-visit clock.} For each model and eye state we took the 416 Dortmund differences \texttt{post} minus \texttt{pre} (208 people, two visits), scaled each per-electrode feature by its standard deviation, and fitted a ridge regression without intercept to a target of $+1$, choosing the penalty by 5-fold cross-validation over people. The direction was then frozen and applied to other laboratories on the shared electrodes, with features scaled by the target dataset's own standard deviation; no target label was used. The score is the share of within-person pairs in which the later recording gets the higher reading (chance $50\%$), averaged over four pretrained models and both eye states. On COG-BCI the rules were written and hashed before any of its EEG was downloaded. The clock passes if accuracy is at least $65\%$, its lower $95\%$ limit exceeds $55\%$, and it beats the best of three simple baselines (loudness, and head-averaged band power under two references) by at least 5 points. Two further tests had their own bars (Appendix~\ref{app:clock}). To measure the cost to benchmarks, subject-disjoint task classifiers were trained either with one task always recorded before the other (\emph{fixed}) or with both orders equally often (\emph{balanced}), using equal numbers of training recordings and the same test recordings.
\section{Results}
\label{sec:results}

\subsection{Identification within a recording and across visits}
\label{sec:res_mirage}

\begin{figure}[t]
  \centering
  \includegraphics[width=\textwidth]{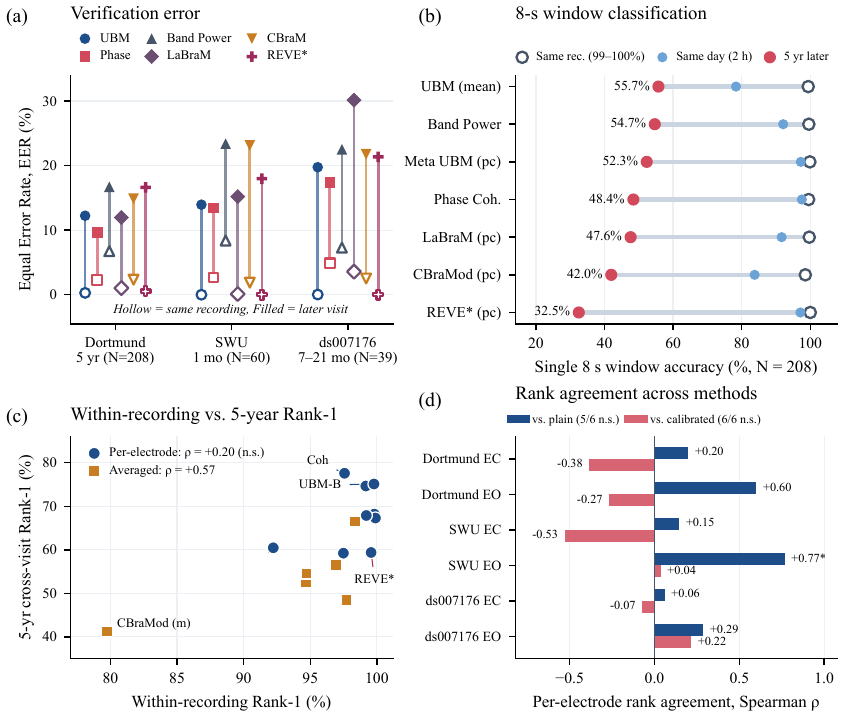}
  \caption{Within-recording saturation versus cross-visit degradation across three cohorts.
  (a) Open-set Equal Error Rate (EER, lower is better) for plain eyes-closed embeddings rises from near zero within a recording (hollow markers) to 9.7--30.2\% across visits (filled markers), including a 40$\times$ increase on Meta UBM over five years.
  (b) Direct replication of 2026 single-window closed-set subject probes (8-s windows, Dortmund EC, $N=208$, chance $0.5\%$): every method sits at 98.6--100.0\% inside one recording, then drops to 32.5--55.7\% five years later, with classical Band Power exceeding every per-electrode foundation model.
  (c) Within-recording vs.\ 5-year Rank-1 on Dortmund EC across deduplicated 9-method sets: per-electrode models saturate in the 95--100\% ceiling zone ($\rho=+0.20$, n.s.).
  (d) Per-electrode rank agreement across all six cohort--state cells: positive but non-significant in 5/6 cells plain-vs.-plain (with $k=9$, significance requires $\rho \gtrsim 0.7$) and non-significant in 6/6 cells against calibrated matchers.}
  \label{fig:mirage}
\end{figure}

Inside a single recording session, every pretrained EEG foundation model achieves near-ceiling subject verification. Across all three cohorts, plain eyes-closed Meta UBM (\texttt{\_pc}) scored $0.3\%$ EER ($99.8\%$ Rank-1) on Dortmund, $0.0\%$ EER ($100.0\%$ Rank-1) on SWU, and $0.0\%$ EER ($99.9\%$ Rank-1) on \texttt{ds007176} (Table~\ref{tab:main_ladder}). Once the cap was removed and re-applied on a later visit, open-set verification degraded steeply in every model and cohort (Figure~\ref{fig:mirage}a). On plain UBM (\texttt{\_pc}), EER rose 40-fold to $12.2\%$ at five years on Dortmund ($75.1\%$ Rank-1 at $G=52$, $91.8\%$ Rank-5, $52.3\%$ TAR@1\%FAR), to $14.0\%$ at one month on SWU ($71.1\%$ Rank-1 at $G=15$), and to $19.8\%$ at 7--21~months on \texttt{ds007176} ($71.1\%$ Rank-1 at $G\approx 10$). LaBraM ($12.0$--$30.2\%$ EER), CBraMod ($14.9$--$23.1\%$), and published-filter REVE ($16.6$--$21.4\%$) showed the same multi-fold EER inflation. Notably, our training-free Phase Coherency (CAR) baseline reached $9.7\%$ EER and $77.6\%$ Rank-1 on 5-year Dortmund EC ($N=208$), consistent with the strong long-term phase persistence reported by \citet{goldstein2026fingerprints} ($N=206$).

This cross-visit drop is not specific to untrained cosine matching. Replicating the 8-s single-window linear subject classifier used in 2026 diagnostic audits \citep{lin2026identitytrap,deng2026deft} produced an even larger gap (Figure~\ref{fig:mirage}b). On Dortmund EC ($N=208$, chance $0.5\%$), every foundation model and classical baseline scored $98.6$--$100.0\%$ inside the same recording, then dropped to $32.5$--$55.7\%$ five years later. REVE fell 67.5 points from $100.0\%$ to $32.5\%$ (last overall), while classical Band Power ($54.7\%$) outperformed every per-electrode foundation model (Meta UBM $52.3\%$, LaBraM $47.6\%$, CBraMod $42.0\%$). SWU ($N=60$) showed the same single-window drop one month later ($97.7$--$100.0\% \rightarrow 37.4$--$63.3\%$).

Because per-electrode representations cluster tightly near the 95--100\% ceiling inside one recording, within-recording leaderboards are only weakly informative of cross-visit rankings (Figure~\ref{fig:mirage}c--d). Across deduplicated 9-method sets (3 CAR classical baselines + 6 per-electrode foundation models), all six plain within-recording vs.\ cross-visit Spearman correlations were positive, yet with $k=9$ methods (where significance requires $\rho \gtrsim 0.7$) five of six were non-significant (Dortmund EC $+0.20$, EO $+0.60$; SWU EC $+0.15$; \texttt{ds007176} EC $+0.06$, EO $+0.29$; all $p \ge 0.088$; SWU EO reached $+0.77, p=0.016$). Against calibrated cross-visit matchers or window probes, rank correlations were near zero or negative across all 6 cells ($\rho = -0.53$ to $+0.22$, all $p \ge 0.14$; on SWU EC window probes, all 9 methods tied at $100.0\%$).

\begin{table}[t]
  \centering
  \caption{Longitudinal verification (EER) and identification (Rank-1) across three cohorts (Eyes Closed). Open-set EER (\%) allows direct cross-cohort comparison across differing gallery sizes ($G=52, 15, \approx 10$). Within-recording (WR) Rank-1 is contrasted against plain cross-visit Rank-1/EER, unsupervised \texttt{pca20}, and 20-D same-day NAP (forward V0$\rightarrow$V1 NAP on \texttt{ds007176} unseen future visits V2--V4). Complete Eyes-Open results appear in Appendix Table~\ref{tab:supp_eo}.}
  \label{tab:main_ladder}
  \small
  \resizebox{\textwidth}{!}{%
  \begin{tabular}{@{}l*{3}{rrrr}@{}}
    \toprule
    & \multicolumn{4}{c}{Dortmund EC (5 yr, $N=208$, $G=52$)}
    & \multicolumn{4}{c}{SWU EC (1 mo, $N=60$, $G=15$)}
    & \multicolumn{4}{c}{\texttt{ds007176} EC (7--21 mo, $N=39$)} \\
    \cmidrule(lr){2-5}\cmidrule(lr){6-9}\cmidrule(lr){10-13}
    Representation & WR & Plain (EER) & \texttt{pca20} & NAP (EER) & WR & Plain (EER) & \texttt{pca20} & NAP (EER) & WR & Plain (EER) & \texttt{pca20} & Fwd-NAP \\
    \midrule
    \multicolumn{13}{l}{\textit{Pretrained Foundation Models (Per-Electrode, \texttt{\_pc})}} \\
    Meta UBM-Base & 99.8 & 75.1 (12.2) & 81.9 & 87.5 (5.8) & 100.0 & 71.1 (14.0) & 76.1 & 77.5 (12.0) & 99.9 & 71.1 (19.8) & 79.7 & 77.7 \\
    Meta UBM-Small & 99.9 & 67.3 (14.7) & 74.8 & 81.1 (7.4) & 100.0 & 65.1 (15.9) & 71.0 & 72.5 (13.8) & -- & -- & -- & -- \\
    Meta UBM-Tiny & 99.8 & 68.2 (13.8) & 75.9 & 81.4 (7.6) & 100.0 & 64.6 (15.6) & 72.6 & 73.9 (13.0) & 100.0 & 62.0 (23.2) & 73.1 & 71.8 \\
    LaBraM-Base (0.1 Hz) & 99.2 & 67.9 (12.0) & 75.7 & 80.8 (6.9) & 100.0 & 64.8 (15.2) & 73.6 & 73.9 (13.1) & 98.9 & 51.9 (30.2) & 66.9 & 64.8 \\
    CBraMod (0.1 / 0.3 Hz)\textsuperscript{a} & 97.5 & 59.2 (14.9) & 67.7 & 73.6 (9.6) & 99.2 & 47.3 (23.1) & 59.8 & 61.1 (16.9) & 99.2 & 66.4 (21.8) & 72.7 & 73.1 \\
    REVE-Base (pub. filt.)\textsuperscript{b} & 99.6 & 59.4 (16.6) & 64.5 & 67.0 (11.7) & 100.0 & 60.7 (18.0) & 63.7 & 62.6 (17.6) & 100.0 & 67.5 (21.4) & 69.8 & 71.7 \\
    \midrule
    \multicolumn{13}{l}{\textit{Channel-Averaged (\texttt{\_mean}) \& Random-Weight Controls}} \\
    Meta UBM-Base (\texttt{\_mean}) & 98.4 & 66.5 (14.0) & 70.3 & 82.4 (7.3) & 97.3 & 58.2 (19.5) & 66.1 & 74.8 (13.1) & 99.2 & 60.9 (23.7) & 68.9 & 76.1 \\
    UBM-Base Random Twin (\texttt{\_pc}) & 60.6 & 27.6 (26.0) & 28.0 & 41.6 (18.1) & 69.5 & 30.3 (32.6) & 36.8 & 40.3 (25.0) & 69.6 & 36.7 (33.8) & 36.0 & 46.1 \\
    \midrule
    \multicolumn{13}{l}{\textit{Classical Microvolt Baselines (Common Average Reference, CAR)}} \\
    Band Power (5 bands) & 92.2 & 60.5 (16.7) & 74.4 & 81.2 (8.1) & 90.7 & 55.2 (23.4) & 68.2 & 68.8 (16.7) & 95.0 & 65.0 (22.5) & 73.9 & 79.2 \\
    Multi-Band Connectivity & 99.2 & 74.7 (10.5) & 80.3 & 85.0 (7.0) & 99.9 & 66.0 (17.4) & 76.3 & 74.0 (14.1) & 99.6 & 76.0 (19.1) & 80.3 & 81.9 \\
    Complex Phase Coherency & 97.6 & 77.6 (9.7) & 84.9 & 88.4 (6.0) & 96.9 & 75.9 (13.5) & 78.9 & 80.2 (12.3) & 95.1 & 75.0 (17.4) & 76.7 & 80.0 \\
    \midrule
    50/50 Score Fusion (UBM + Phase) & -- & \textbf{87.2 (6.6)} & \textbf{91.1} & \textbf{93.7 (3.7)} & -- & \textbf{83.6 (9.4)} & \textbf{87.2} & \textbf{86.3 (9.1)} & -- & \textbf{82.3 (13.8)} & \textbf{87.4} & \textbf{87.9}\textsuperscript{c} \\
    \bottomrule
  \end{tabular}%
  }
  \tabnote{\textsuperscript{a}Dortmund/SWU show baseline 0.1--75~Hz CBraMod; at its published 0.3--75~Hz high-pass, CBraMod reaches 83.5\% NAP on Dortmund EC (Section~\ref{sec:res_hygiene}).\quad
    \textsuperscript{b}REVE uses published 0.5--99.5~Hz on Dortmund/SWU and pre-specified 0.5--75~Hz on \texttt{ds007176}.\quad
    \textsuperscript{c}On \texttt{ds007176} EC, 50/50 fusion achieves 11.7\% EER (AUC 0.950) under \texttt{pca20} and 87.9\% Rank-1 / 11.2\% EER (AUC 0.955) under forward NAP on strictly future visits V2--V4.}
\end{table}

\subsection{Calibration}
\label{sec:res_geometry}

\begin{figure}[t]
  \centering
  \includegraphics[width=\textwidth]{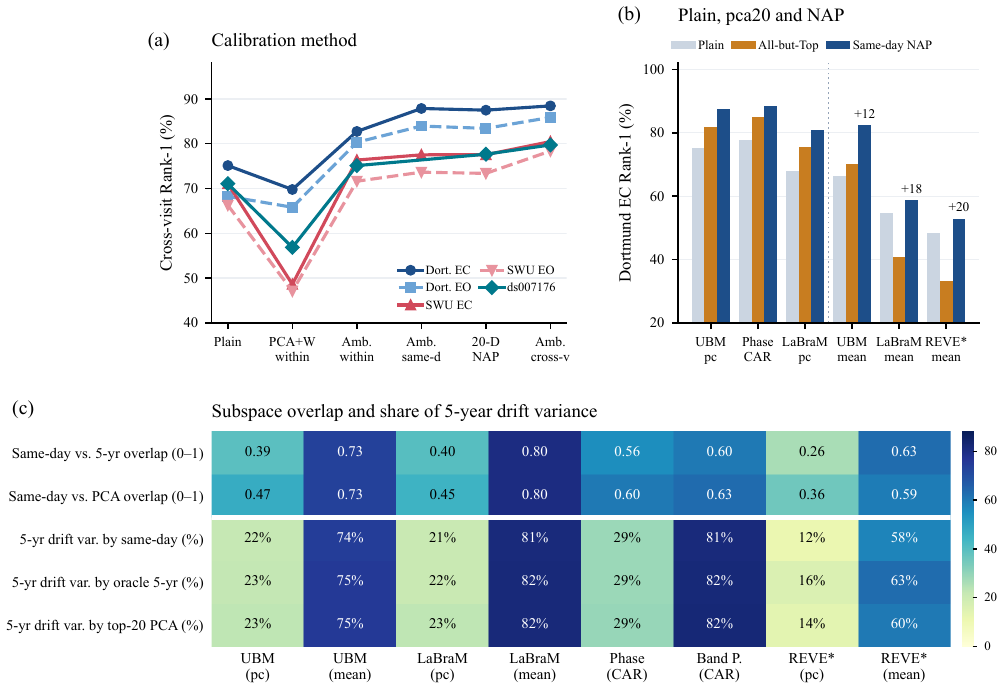}
  \caption{Geometry of cross-visit calibration across cohorts and dimensions.
  (a) Preceding within-recording WCCN with a 100-component PCA bottleneck (\texttt{PCA+W}) degrades UBM across every cohort, whereas ambient-space WCCN (\texttt{Amb.}) improves plain cosine everywhere. Full-space same-day WCCN and 20-D same-day NAP perform virtually identically (gap of 0.0--0.5 points).
  (b) High-dimensional per-electrode features benefit substantially from unsupervised anisotropy removal (\texttt{pca20}: 55--67\% of NAP's gain), whereas in compact averaged embeddings \texttt{pca20} often harms accuracy while same-day NAP adds $+12$ to $+20$ points over \texttt{pca20}.
  (c) Grassmannian subspace overlap and unseen 5-year drift variance captured on Dortmund EC: \texttt{pca20} and 20-D same-day NAP capture nearly identical shares of 5-year drift in compact embeddings (75\% vs.\ 74\% on UBM \texttt{\_mean}; 82\% vs.\ 81\% on LaBraM \texttt{\_mean}), suggesting that NAP's advantage over \texttt{pca20} stems from better preserving genuine-over-impostor separation.}
  \label{fig:geometry}
\end{figure}

In standard pipelines, fitting a within-recording WCCN matcher appeared to \emph{harm} high-dimensional foundation models across visits---dropping UBM (\texttt{\_pc}) from $75.1\% \rightarrow 69.8\%$ on Dortmund EC, $71.1\% \rightarrow 48.6\%$ on SWU EC, and $71.1\% \rightarrow 56.8\%$ on \texttt{ds007176} EC (Figure~\ref{fig:geometry}a). That degradation turned out to be a dimensionality-reduction artifact: compressing $49{,}152$-D embeddings into 100 total-variance principal components before whitening threw away person-specific variance outside the top-100 span. Applying regularized WCCN directly in ambient space (Eq.~\ref{eq:ambwccn}) preserved the orthogonal complement and reversed the sign in every cohort: within-recording ambient WCCN lifted plain UBM to $82.7\%$ ($+7.6, p=0.0001$) on Dortmund EC, $80.3\%$ ($+12.1$) on Dortmund EO, $76.4\%$ ($+5.3$) on SWU EC, $71.6\%$ ($+5.4$) on SWU EO, and $75.1\%$ ($+4.0, p=0.0001$) on \texttt{ds007176} EC.

Replacing full-space same-day covariance whitening with a 20-dimensional orthogonal projection (same-day NAP, Eq.~\ref{eq:nap}) lost virtually no accuracy (Figure~\ref{fig:geometry}a): across Dortmund and SWU (EC and EO), 20-D same-day NAP matched full-space same-day WCCN within $0.0$--$0.5$ points ($87.5\%$ vs.\ $87.9\%$ on Dortmund EC, EER $5.8\%$; $83.4\%$ vs.\ $83.9\%$ EO; $77.5\%$ vs.\ $77.5\%$ SWU EC, EER $12.0\%$; $73.4\%$ vs.\ $73.6\%$ SWU EO), and sat within $1$ point of oracle cross-visit whitening ($88.4\%$).

Comparing same-day NAP against unsupervised \texttt{pca20} clarifies why session labels matter in lower dimensions (Figure~\ref{fig:geometry}b--c). In high-dimensional per-electrode spaces, embeddings are anisotropic, so deleting the top 20 unlabeled principal components recovers 55--67\% of NAP's gain (while removing 20 random directions changes accuracy by $\le 0.3$ pts). In compact channel-averaged embeddings ($D = 200$--$768$), however, \texttt{pca20} actively degrades accuracy (LaBraM \texttt{\_mean} $54.5\% \rightarrow 40.6\%$; REVE \texttt{\_mean} $48.4\% \rightarrow 33.1\%$), whereas same-day NAP outperforms \texttt{pca20} by $+12.1$ pts on UBM, $+18.1$ on LaBraM, and $+19.6$ on REVE (and $+8.8$ pts on \texttt{ds007176}, $p=0.0004$). Crucially, Figure~\ref{fig:geometry}c shows that \texttt{pca20} and same-day NAP capture nearly the \emph{exact same share} of unseen 5-year drift variance in compact embeddings ($75\%$ vs.\ $74\%$ on UBM \texttt{\_mean}; $82\%$ vs.\ $81\%$ on LaBraM \texttt{\_mean}). Drift variance captured alone therefore cannot explain why NAP succeeds where \texttt{pca20} fails; comparing genuine-minus-impostor cross-visit cosines supports a separation difference instead: on LaBraM \texttt{\_mean}, \texttt{pca20} pulls genuine similarity down sharply ($0.613 \rightarrow 0.325$ vs.\ impostor $0.382$, margin $-0.057$), whereas same-day NAP preserves higher genuine similarity ($0.462$ vs.\ impostor $0.435$, margin $+0.027$; UBM \texttt{\_mean} margin $+0.147$ vs.\ $+0.088$), suggesting that NAP removes less person-specific signal than total-variance \texttt{pca20}.

\subsection{Score fusion and per-person errors}
\label{sec:res_fusion}

\begin{figure}[t]
  \centering
  \includegraphics[width=\textwidth]{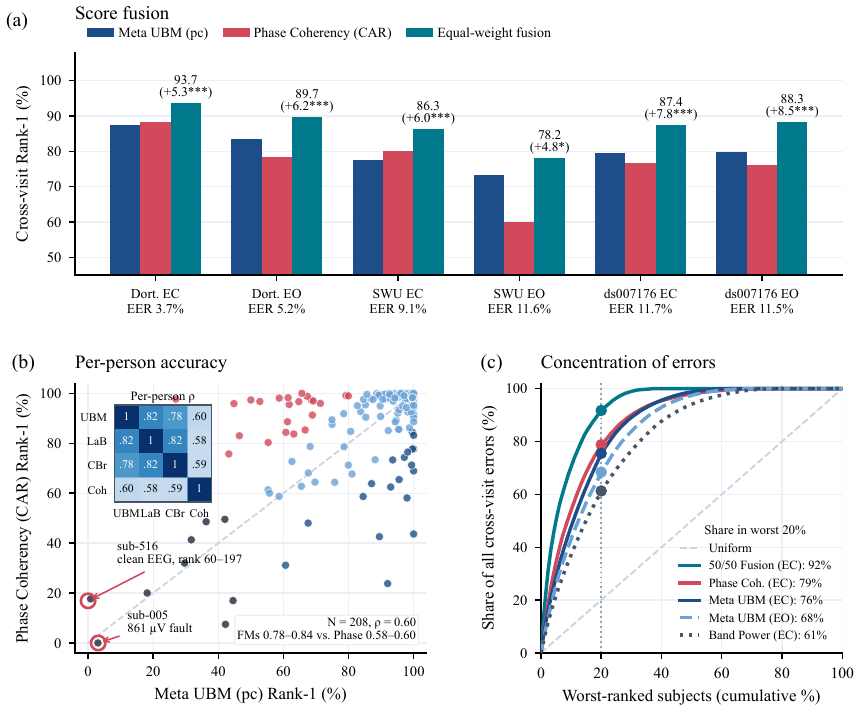}
  \caption{Complementary representations, zero-parameter score fusion, and biometric forensics.
  (a) Equal-weight 50/50 standardized score fusion of Meta UBM (\texttt{\_pc}) and Phase Coherency (CAR) significantly beats both constituents across all six cohort--state cells ($+4.8$ to $+8.5$ pts over the stronger single; verified fusion EER printed below each label).
  (b) Per-person Dortmund EC cross-visit accuracy ($N=208$) shows moderate agreement between UBM and Phase Coherency ($\rho=0.60$), compared with tighter clustering among foundation models ($\rho=0.78$--$0.84$, inset). Red rings mark \texttt{sub-005} (Visit-2 amplifier fault) and \texttt{sub-516} (clean EEG, unexplained cross-visit mismatch).
  (c) Lorenz curves show Doddington biometric-zoo skew: the worst 20\% of individuals account for 76--92\% of all errors.}
  \label{fig:fusion}
\end{figure}

Individually, foundation models and classical phase coherency traded leads by eye state: after same-day NAP, Phase Coherency (CAR) edged out Meta UBM in eyes-closed rest ($88.4\%$ vs.\ $87.5\%$ on Dortmund, EER $6.0\%$ vs.\ $5.8\%$; $80.2\%$ vs.\ $77.5\%$ on SWU), whereas UBM led in eyes-open rest ($83.4\%$ vs.\ $78.3\%$ on Dortmund, EER $6.5\%$ vs.\ $8.9\%$; $73.4\%$ vs.\ $60.0\%$ on SWU, EER $12.2\%$ vs.\ $19.8\%$). Inspecting per-person accuracy clarified the overlap (Figure~\ref{fig:fusion}b, inset): foundation models clustered tightly with one another ($\rho = 0.78$--$0.84$ across UBM, LaBraM, and CBraMod), whereas Phase Coherency showed only moderate correlation with neural models ($\rho = 0.58$--$0.60$), meaning the two families struggle on partly different participants.

Combining them required zero tuned weights. Averaging standardized UBM and Phase Coherency similarities equally (Eq.~\ref{eq:fusion}) beat \emph{both} constituents significantly in all 6 cohort--state cells (Figure~\ref{fig:fusion}a; Table~\ref{tab:fusion_detail}). On 5-year Dortmund EC, 50/50 fusion cut EER from $5.8$--$6.0\%$ down to 3.7\% and lifted Rank-1 to 93.7\% ($+5.3$ pts over Phase Coherency, $p=0.0001$; Rank-5 $98.2\%$; even on uncalibrated plain scores, fusion rose $+9.6$ pts to $87.2\%$, EER $6.6\%$). Consistent gains held on Dortmund EO (EER $5.2\%$, $89.7\%$ Rank-1), SWU EC (EER $9.1\%$, $86.3\%$), SWU EO (EER $11.6\%$, $78.2\%$), and holdout \texttt{ds007176} (EER $11.7\%$ EC / $11.5\%$ EO; Rank-1 $87.4\%$ / $88.3\%$; AUC $0.950$ / $0.951$; Holm $p \le 0.001$). Adding Band Power as a third equal-weight stream contributed at most $0.2$--$1.9$ points.

\begin{table}[t]
  \centering
  \caption{Zero-parameter 50/50 score fusion (Meta UBM \texttt{\_pc} + Phase Coherency CAR) across all cohorts and eye states. Margins ($\Delta$) compare fusion against the \emph{stronger} individual constituent. Calibration uses 20-D same-day NAP on Dortmund/SWU and unsupervised \texttt{pca20} on \texttt{ds007176} (matching pre-specified H7).}
  \label{tab:fusion_detail}
  \small
  \resizebox{\textwidth}{!}{%
  \begin{tabular}{@{}lccccccccc@{}}
    \toprule
    & \multicolumn{2}{c}{Meta UBM (\texttt{\_pc})}
    & \multicolumn{2}{c}{Phase Coh.\ (CAR)}
    & \multicolumn{4}{c}{50/50 Score Fusion (0 tuned wts)} & \\
    \cmidrule(lr){2-3}\cmidrule(lr){4-5}\cmidrule(lr){6-9}
    Cohort / State & R1 (\%) & EER (\%) & R1 (\%) & EER (\%) & R1 (\%) & R5 (\%) & EER (\%) & $\Delta$ vs.\ Best & $p$-value \\
    \midrule
    Dortmund EC (5 yr, NAP) & 87.5 & 5.8 & 88.4 & 6.0 & \textbf{93.7} & 98.2 & \textbf{3.7} & $+5.3$ & $0.0001$ \\
    Dortmund EO (5 yr, NAP) & 83.4 & 6.5 & 78.3 & 8.9 & \textbf{89.7} & 97.4 & \textbf{5.2} & $+6.2$ & $0.0001$ \\
    SWU EC (1 mo, NAP)      & 77.5 & 12.0 & 80.2 & 12.3 & \textbf{86.3} & 97.6 & \textbf{9.1} & $+6.0$ & $0.0009$ \\
    SWU EO (1 mo, NAP)      & 73.4 & 12.2 & 60.0 & 19.8 & \textbf{78.2} & 96.9 & \textbf{11.6} & $+4.8$ & $0.0210$ \\
    \texttt{ds007176} EC (\texttt{pca20}) & 79.7 & 15.5 & 76.7 & 16.2 & \textbf{87.4} & -- & \textbf{11.7} & $+7.8$ & $0.0010$\textsuperscript{a} \\
    \texttt{ds007176} EO (\texttt{pca20}) & 79.8 & 14.8 & 76.2 & 17.6 & \textbf{88.3} & -- & \textbf{11.5} & $+8.5$ & $0.0008$\textsuperscript{a} \\
    \bottomrule
  \end{tabular}%
  }
  \tabnote{\textsuperscript{a}Holm--Bonferroni corrected confirmatory $p$-value (max $p$ against both singles; fusion exceeds Phase Coherency by $+10.7$ pts in EC and $+12.0$ pts in EO, both $p=0.0001$).}
\end{table}

\paragraph{Where the errors are.} Errors concentrated heavily in a small tail of participants: mirroring Doddington's biometric menagerie \citep{doddington1998zoo}, the worst 20\% of Dortmund participants accounted for $76\%$ of UBM errors, $79\%$ of Phase Coherency errors, and $92\%$ of 50/50 fusion errors (Figure~\ref{fig:fusion}c). Inspecting the lowest-ranked participants in public \texttt{ds005385} flagged two concrete anomalies (we did not verify whether these correspond to the two subjects omitted in \citealt{goldstein2026fingerprints}'s $N=206$ sample): \texttt{sub-005} had clean Visit-1 EEG ($11$--$22\,\mu\text{V}$ median) but an extreme broadband Visit-2 fault across all 64 channels ($861\,\mu\text{V}$ EC / $452\,\mu\text{V}$ EO, alpha erased; cross-visit rank 100--171/208 despite rank~1 inside Visit~2); meanwhile, \texttt{sub-516} had clean, alpha-normal EEG on both visits ($13$--$22\,\mu\text{V}$, clear $10.1$--$10.5$~Hz posterior alpha peaks) yet ranked 60th--197th of 208 against itself across visits on both UBM and Phase Coherency despite ranking 1st within Visit~2. Because no single consistent nearest-neighbor partner emerged across both models and eye states, we classify \texttt{sub-516} conservatively as an unexplained cross-visit mismatch warranting verification with the dataset maintainers. In an exploratory zero-overlap check on the clean Dortmund subset ($n=179$, excluding the 29 highest-amplitude participants), a participant's 2-hour eyes-open stability correlated moderately with their 5-year eyes-closed survival---using completely disjoint recordings---across all representations (Band Power $\rho=+0.324$, $p=9.7\times 10^{-6}$; Phase Coherency $\rho=+0.290$, $p=8.1\times 10^{-5}$; CBraMod $\rho=+0.263$; LaBraM $\rho=+0.241$; Meta UBM $\rho=+0.228$, $p=0.0021$; vs.\ within-recording UBM $\rho=-0.032$, $p=0.67$), suggesting that individual temporal stability contributes modestly beyond isolated bad recordings.

\subsection{Pretraining controls and group-level decoding}
\label{sec:res_mech}

\begin{figure}[t]
  \centering
  \includegraphics[width=\textwidth]{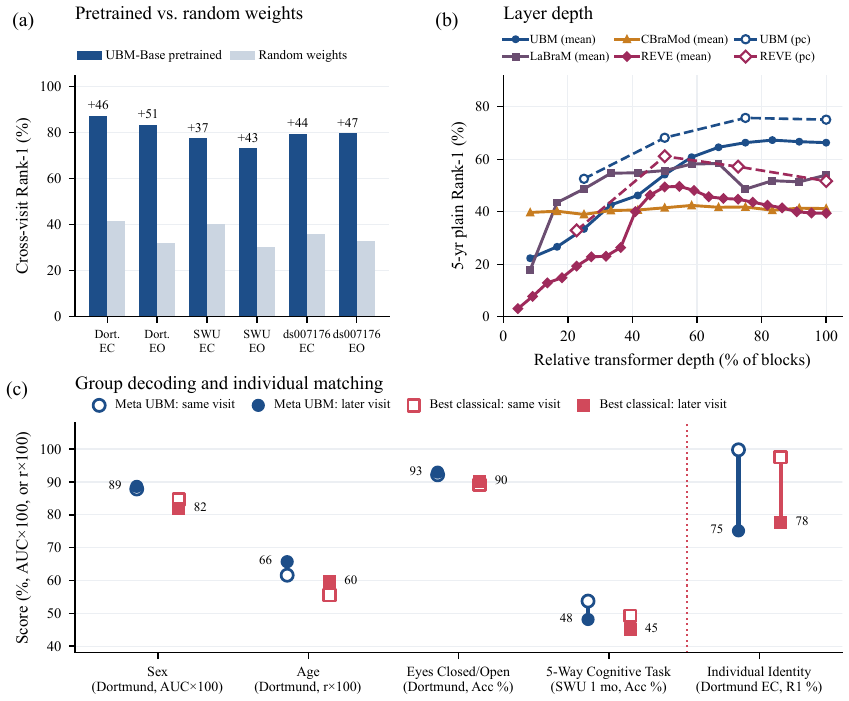}
  \caption{Pretraining controls, layer depth, and group-vs.-individual dissociation.
  (a) Pretrained UBM-Base beats its identical-architecture random-weight twin by $+37.2$ to $+51.4$ points across every cohort and eye state.
  (b) Transformer layer depth profiles on Dortmund EC: UBM increases toward upper layers (9--12), whereas REVE's mid-depth peak failed to replicate on untouched \texttt{ds007176} (H8).
  (c) Group-level decoding vs.\ individual identity: Sex AUC, Age correlation, Eyes accuracy (Dortmund, 5-year gap), and 5-way task decoding (SWU, 1-month gap) remain stable across visits---with UBM leading classical baselines on all four---while individual identification drops 25 percentage points.}
  \label{fig:mech}
\end{figure}

To isolate the contribution of pretraining for a fixed architecture \citep[paralleling][on decoding tasks]{mayelasserre2026promises}, we evaluated identical-architecture random-weight twins under identical preprocessing (Figure~\ref{fig:mech}a). Pretrained UBM-Base exceeded its random twin by $+37.2$ to $+51.4$ points across every cohort and eye state (Dortmund EC $+45.9$, EO $+51.4$; SWU EC $+37.2$, EO $+42.9$; \texttt{ds007176} EC $+43.7$ [Holm $p=0.0008$], EO $+47.0$), with a comparable gap on LaBraM (\texttt{ds007176} EC $+34.5$ pts). Because pretraining also lifted within-recording accuracy substantially (UBM-Base Dortmund EC $60.6\% \rightarrow 99.8\%$), this gain reflects improved overall representation quality rather than longitudinal persistence selectively. Across UBM parameter scales, only Base clearly pulled ahead (beating Tiny by $+6.1$ to $+8.5$ pts), whereas Tiny matched or slightly exceeded Small in 5 of 6 eyes-closed comparisons (plain, \texttt{pca20}, and NAP on Dortmund and SWU; Table~\ref{tab:main_ladder}; Small was not evaluated on \texttt{ds007176}).

Cross-visit individual drift did not compromise population-level biomedical decoding, revealing a clean group-vs.-individual dissociation (Figure~\ref{fig:mech}c; Appendix Table~\ref{tab:supp_downstream}). Linear probes trained solely on Visit~1 and tested on unseen participants five years later showed virtually zero degradation, and foundation models outperformed every classical baseline across all four tasks: Sex AUC reached $0.912$ on REVE and $0.887$ on UBM (vs.\ $0.819$ Connectivity CAR); Age correlation reached $r = 0.657$ (MAE $8.9$~yr) on UBM (vs.\ $r = 0.597$ Connectivity FCz), with a $-2.7$ to $-3.9$~yr Visit-2 prediction bias closely tracking expected ridge regression-to-the-mean attenuation $(r^2 - 1)\cdot 5.17$; Eye-state accuracy reached $94.7\%$ (\texttt{\_mean}) / $93.0\%$ (\texttt{\_pc}) on UBM (vs.\ $90.1\%$ Band Power); and SWU 5-way task decoding one month later reached $48.1\%$ on UBM (vs.\ $45.0\%$ Connectivity CAR and $39.9\%$ Phase Coherency).

\paragraph{Post-hoc analyses.} Two post-hoc analyses outside the pre-specified family shed further light on how pretrained embeddings respond to unsupervised component removal and same-day state shifts (Figure~\ref{fig:emergent}; additional exploratory REVE depth and perturbation diagnostics appear in Appendix~\ref{app:exp}):

\begin{figure}[t]
  \centering
  \includegraphics[width=\textwidth]{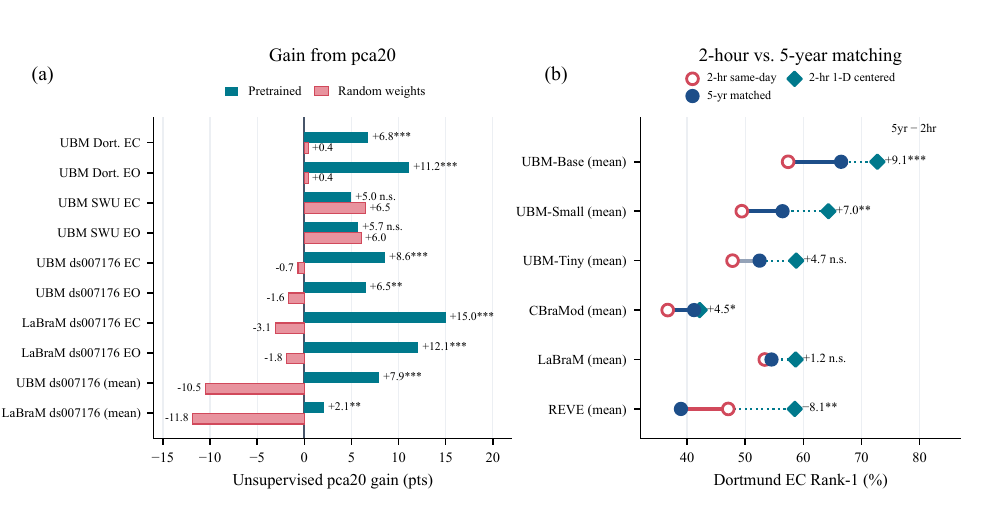}
  \caption{Post-hoc exploratory analyses of unsupervised \texttt{pca20} and same-day fatigue shifts.
  (a) Paired comparison of unsupervised \texttt{pca20} gains on pretrained encoders vs.\ identical random-weight twins across all three cohorts ($^{**}p \le 0.005$, $^{***}p \le 0.001$; SWU n.s., $p > 0.6$).
  (b) All six channel-averaged (\texttt{\_mean}) foundation models on Dortmund EC comparing plain 2-hour same-day accuracy (across the cognitive battery) against plain 5-year matched-state accuracy and 1-D cohort mean-centered 2-hour accuracy (\texttt{plain\_bc}).}
  \label{fig:emergent}
\end{figure}

First, unsupervised \texttt{pca20} helps pretrained models but fails or hurts random twins on Dortmund and \texttt{ds007176} (Figure~\ref{fig:emergent}a). Deleting the top 20 recording PCs improved pretrained UBM and LaBraM by $+6.5$ to $+15.0$ pts across Dortmund and \texttt{ds007176} (\texttt{\_pc}), but yielded zero or negative change on identical random twins (Dortmund EC $+6.8$ vs.\ $+0.4$, paired permutation $p=0.0002$; EO $+11.2$ vs.\ $+0.4$, $p=0.0001$; \texttt{ds007176} UBM EC $+8.6$ vs.\ $-0.7$, $p=0.0008$; LaBraM EC $+15.0$ vs.\ $-3.1$, $p=0.0001$; \texttt{\_mean} twins $-10.5$ to $-11.8$ pts, $p \le 0.005$)---even though supervised NAP still improved those random twins ($+6$ to $+14$ pts). This pattern did \emph{not} hold on SWU ($N=60$), where random UBM (\texttt{\_pc}) also gained $+6.5$/$+6.0$ pts vs.\ pretrained $+5.0$/$+5.7$ pts ($p > 0.6$).

Second, in channel-averaged (\texttt{\_mean}) embeddings on Dortmund EC, 2-hour cognitive fatigue shifted several foundation models more than 5 years at matched fatigue state (Figure~\ref{fig:emergent}b). Because Dortmund cross-visit pairs match fatigue state (\texttt{1pre}$\leftrightarrow$\texttt{2pre}, \texttt{1post}$\leftrightarrow$\texttt{2post}) whereas same-day pairs cross the 2-hour cognitive battery (\texttt{pre}$\leftrightarrow$\texttt{post}), 5-year plain Rank-1 significantly exceeded 2-hour Rank-1 in 3 of 6 \texttt{\_mean} models (UBM-Base $66.5\%$ vs.\ $57.4\%$, $+9.1$ pts, $p=0.0003$; UBM-Small $+7.0$, $p=0.005$; CBraMod $+4.5$, $p=0.043$), was non-significant in 2 (UBM-Tiny $+4.7$, $p=0.051$; LaBraM $+1.2$, $p=0.61$), and ran significantly in the \emph{opposite} direction for REVE ($39.0\%$ vs.\ $47.1\%$, $-8.1$ pts, $p=0.0028$). Held-out linear probes confirmed that foundation models decode 2-hour \texttt{pre} vs.\ \texttt{post} state far more strongly than classical phase or power (UBM-Base \texttt{\_mean} $86.6\%$ on Visit~1, generalizing $84.5\%$ five years later, vs.\ $62.5\%$ Phase Coherency and $64.5\%$ Band Power; Appendix Figure~\ref{fig:supp_diag}a); subtracting just the 1-D cohort-mean \texttt{pre}--\texttt{post} shift (\texttt{plain\_bc}) raised UBM 2-hour accuracy $+15.3$ pts to $72.7\%$, and no inversion appeared on SWU (where 90-min state decoding was $68.8\%$ and 90-min matching exceeded 1-month by $+30.3$ pts). We use ``fatigue state'' here as shorthand for before versus after the battery; Section~\ref{sec:res_clock} shows that a shift of this kind transfers across laboratories, but its cause is not identified.

\subsection{Effects of filtering, referencing, and gallery composition}
\label{sec:res_hygiene}

\begin{figure}[t]
  \centering
  \includegraphics[width=\textwidth]{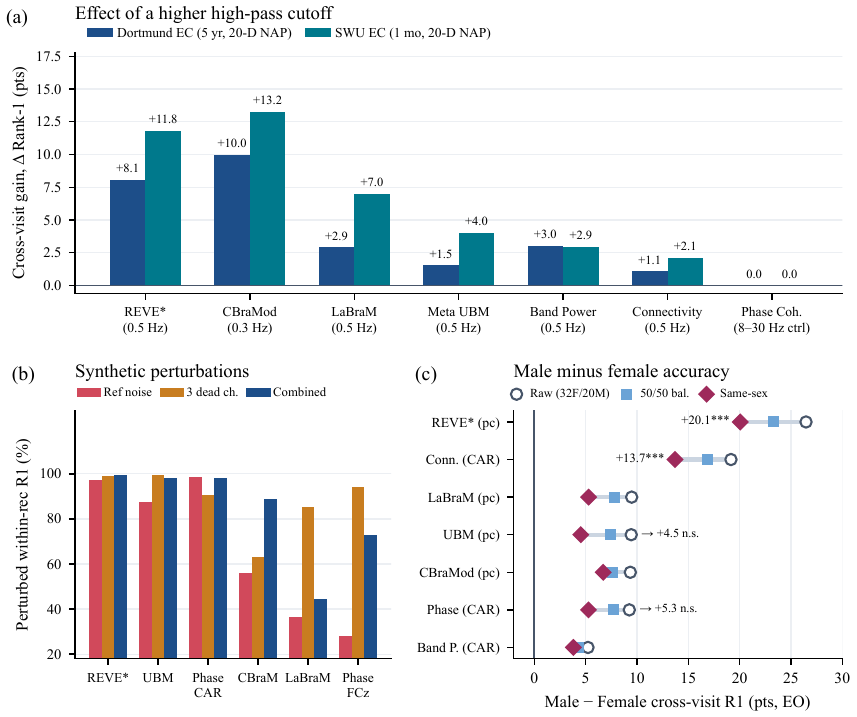}
  \caption{EEG benchmark hygiene: filter cutoffs, perturbation mismatch, and gallery sex confounds.
  (a) Lifting the low-end high-pass cutoff from $0.1$ to $0.3$--$0.5$~Hz improves cross-visit accuracy for every broadband neural and classical method across Dortmund and SWU (20-D NAP), while leaving 8--30~Hz Phase Coherency unchanged ($0.0$ exact negative control); complete 6-cell matrix in Appendix Table~\ref{tab:supp_hp05}.
  (b) Synthetic perturbation mismatch on Dortmund EC: REVE ranks \#1 under synthetic reference noise, dead channels, and combined artifacts (97--99\%) despite ranking lowest among neural models across real visits.
  (c) Decomposing Dortmund EO male-minus-female gaps: equal-size same-sex galleries remove significance on UBM and Phase Coherency, while REVE ($+20.1^{***}$) and Connectivity CAR ($+13.7^{***}$) retain genuine sex disparities.}
  \label{fig:hygiene}
\end{figure}

Evaluating REVE and CBraMod at UBM's $0.1$--$75$~Hz filter substantially understated their cross-visit accuracy. A $2 \times 2$ factorization on REVE showed that raising the low-end high-pass cutoff ($0.1 \rightarrow 0.5$~Hz) drove the entire gain ($+7.2$ to $+16.8$ pts plain across all three cohorts, all $p=0.0001$), whereas extending the upper passband ($75 \rightarrow 99.5$~Hz) added $-2.2$ to $+0.2$ pts (and un-notched 100~Hz harmonics on SWU hurt until notched). CBraMod's published $0.3$~Hz cutoff similarly added $+8.1$ to $+17.6$ pts ($83.5\%$ NAP on Dortmund EC).

An exploratory $0.1 \rightarrow 0.5$~Hz fairness sweep across all models and cohorts (Figure~\ref{fig:hygiene}a; full 6-cell matrix in Appendix Table~\ref{tab:supp_hp05}) showed that every broadband representation gained calibrated Rank-1 accuracy from removing sub-$0.5$~Hz drift---including Meta UBM ($+1.1$ to $+7.4$ pts across all six cells, with one metric exception where Dortmund EC plain EER nudged $12.2\% \rightarrow 12.9\%$) and LaBraM ($+1.6$ to $+7.1$ pts)---while 8--30~Hz Phase Coherency moved by exactly $0.0$ points in all six cells as a negative control. At matched $0.3$--$0.5$~Hz on Dortmund EC (20-D NAP), model ordering remained stable: Meta UBM led foundation models at $89.0\%$, tied with Phase Coherency ($88.4\%$, $+0.6$, $p=0.56$), ahead of LaBraM ($83.7\%$), CBraMod ($83.5\%$), and REVE mid-depth ($79.8\%$). Across all three cohorts at $0.5$~Hz, UBM tied Phase Coherency in EC ($+0.6, +1.3, +4.1$; all n.s.) and exceeded it in EO ($+7.1, +20.8, +6.5$; all $p \le 0.04$).

Finally, switching classical baselines from native reference to CAR added $+8.1$ pts for Dortmund Connectivity and $+14.9$ (Phase Coherency) to $+21.1$ pts (Connectivity) on mastoid-referenced \texttt{ds007176}. In Dortmund EO, raw male-minus-female gaps ($+9.3$ to $+26.5$ pts) were roughly half explained by Dortmund's 62.5\%-female gallery placing women against $\sim$31 same-sex distractors vs.\ $\sim$19 for men (Figure~\ref{fig:hygiene}c): in equal-size same-sex galleries, UBM ($+4.5$ pts, $p=0.09$) and Phase Coherency ($+5.3$ pts, $p=0.07$) dropped to non-significance, whereas REVE ($+20.1$ pts, $p<0.001$; EER $15.6\%$ F vs.\ $8.3\%$ M) and Connectivity CAR ($+13.7$ pts, $p<0.001$) retained genuine disparities (synthetic-perturbation details and sex cosine breakdowns appear in Appendix~\ref{app:exp}).

\subsection{Pre-specified tests on \texttt{ds007176}}
\label{sec:res_prereg}

\begin{figure}[t]
  \centering
  \includegraphics[width=\textwidth]{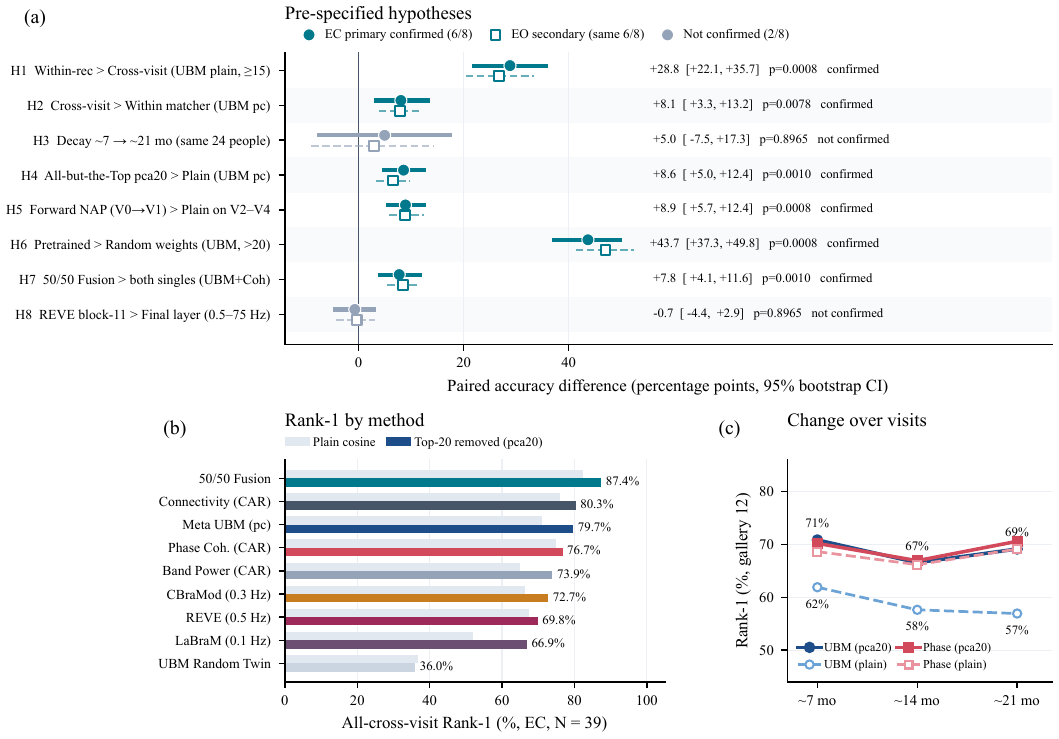}
  \caption{Confirmatory validation on holdout cohort \texttt{ds007176}.
  (a) Confirmatory forest plot of all eight pre-specified hypotheses with participant-level 95\% bootstrap CIs and Holm-adjusted $p$-values: 6/8 confirm in primary EC (circles) and the exact same 6/8 confirm in secondary EO (hollow squares), with 0/8 contradicted.
  (b) Design~A ($N=39$) EC cross-visit leaderboard: zero-parameter 50/50 fusion leads every single representation at $87.4\%$ Rank-1 ($11.7\%$ EER).
  (c) Within-cohort trajectory across the 24 complete-visit participants (Design~C, fixed gallery 12; H3): plain UBM shifts modestly from $61.9\%$ ($\sim$7~mo) to $56.9\%$ ($\sim$21~mo, n.s., underpowered at $n=24$), while calibrated trajectories stay near 67--71\%.}
  \label{fig:ds3}
\end{figure}

Prior to downloading any \texttt{ds007176} EEG files, we froze eight directional hypotheses, the Holm--Bonferroni confirmatory family, and an automated rule selecting REVE's filter ($0.5$--$75$~Hz) strictly from Dortmund+SWU averages. Six core predictions confirmed out-of-sample (Figure~\ref{fig:ds3}; Table~\ref{tab:prereg}): within-recording vs.\ cross-visit degradation (H1: $+28.8$ pts, Holm $p=0.0008$), cross-visit vs.\ within-recording matcher gain (H2: $+8.1$ pts, $p=0.0078$; secondary H2e confirmed ambient WCCN improves plain by $+4.0$ pts while PCA-squeezed H2d drops $-14.2$ pts), All-but-the-Top gain (H4: $+8.6$ pts, $p=0.0010$), strictly forward NAP trained on Visits V0$\rightarrow$V1 of other people generalizing to unseen Visits V2--V4 (H5: $+8.9$ pts, $p=0.0008$), pretraining gain over random twins (H6: $+43.7$ pts, $p=0.0008$), and zero-parameter 50/50 fusion beating \emph{both} UBM and Phase Coherency (H7: $+7.8$ / $+10.7$ pts, Holm $p=0.0010$). The exact same 6/8 verdicts held in secondary EO tests.

The two unconfirmed predictions establish clear boundary conditions. On H3 (within-cohort decay from $\sim$7 to $\sim$21~months among the 24 complete-visit adults; Figure~\ref{fig:ds3}c), plain UBM moved in the predicted direction ($61.9\% \rightarrow 56.9\%$, $+5.0$ pts) with wide uncertainty ($[-7.5, +17.3]$, $p=0.90$), indicating that the main loss occurs upon initial cap re-application rather than rapid year-two decay. On H8, REVE's block-11 mid-depth advantage did not replicate at $0.5$--$75$~Hz on plain cosine scores ($-0.7$ pts, $p=0.90$), preventing an over-generalized claim about intermediate REVE layers (exploratory Dortmund/calibrated REVE depth details are reported in Appendix~\ref{app:exp}).

\begin{table}[t]
  \centering
  \caption{Pre-specified confirmatory scorecard on holdout cohort \texttt{ds007176} (locally frozen prior to EEG download). Primary EC hypotheses are Holm--Bonferroni corrected as one 8-test family; secondary EO results replicate the exact same 6/8 verdicts.}
  \label{tab:prereg}
  \small
  \resizebox{\textwidth}{!}{%
  \begin{tabular}{@{}clrrclrrl@{}}
    \toprule
    & & \multicolumn{4}{c}{Primary: Eyes Closed (EC)} & \multicolumn{3}{c}{Secondary: Eyes Open (EO)} \\
    \cmidrule(lr){3-6}\cmidrule(lr){7-9}
    ID & Pre-Specified Directional Hypothesis & $\Delta$ (pts) & 95\% CI & Holm $p$ & Verdict & $\Delta$ (pts) & Holm $p$ & Verdict \\
    \midrule
    H1 & Within-rec $\gg$ Cross-visit (UBM plain; $\ge 15$) & $+28.8$ & $[+22.1, +35.7]$ & $0.0008$ & confirmed & $+26.7$ & $0.0008$ & confirmed \\
    H2 & Cross-visit $>$ Within matcher (UBM \texttt{\_pc}) & $+8.1$ & $[+3.3, +13.2]$ & $0.0078$ & confirmed & $+7.9$ & $0.0018$ & confirmed \\
    H3 & Decay $\sim$7 mo $\rightarrow$ $\sim$21 mo (same $n=24$, plain) & $+5.0$ & $[-7.5, +17.3]$ & $0.8965$ & not confirmed & $+3.0$ & $1.0000$ & not confirmed \\
    H4 & All-but-the-Top (\texttt{pca20}) $>$ Plain (UBM \texttt{\_pc}) & $+8.6$ & $[+5.0, +12.4]$ & $0.0010$ & confirmed & $+6.5$ & $0.0012$ & confirmed \\
    H5 & Forward NAP (V0$\rightarrow$V1) $>$ Plain on V2--V4 ($n=37$) & $+8.9$ & $[+5.7, +12.4]$ & $0.0008$ & confirmed & $+8.9$ & $0.0008$ & confirmed \\
    H6 & Pretrained $\gg$ Random twin (UBM \texttt{pca20}; $> 20$) & $+43.7$ & $[+37.3, +49.8]$ & $0.0008$ & confirmed & $+47.0$ & $0.0008$ & confirmed \\
    H7 & 50/50 Fusion $>$ \emph{both} UBM \& Phase Coh.\ (\texttt{pca20}) & $+7.8$\textsuperscript{a} & $[+4.1, +11.6]$ & $0.0010$ & confirmed & $+8.5$\textsuperscript{a} & $0.0008$ & confirmed \\
    H8 & REVE block-11 $>$ Final layer (0.5--75 Hz, plain) & $-0.7$ & $[-4.4, +2.9]$ & $0.8965$ & not confirmed & $-0.3$ & $1.0000$ & not confirmed \\
    \bottomrule
  \end{tabular}%
  }
  \tabnote{\textsuperscript{a}Smaller of the two paired fusion margins shown (fusion vs.\ Phase Coherency alone: $+10.7$ pts in EC, $+12.0$ pts in EO; both $p=0.0001$).}
\end{table}

\subsection{A within-visit clock shared across laboratories}
\label{sec:res_clock}

\begin{figure}[t]
  \centering
  \includegraphics[width=\textwidth]{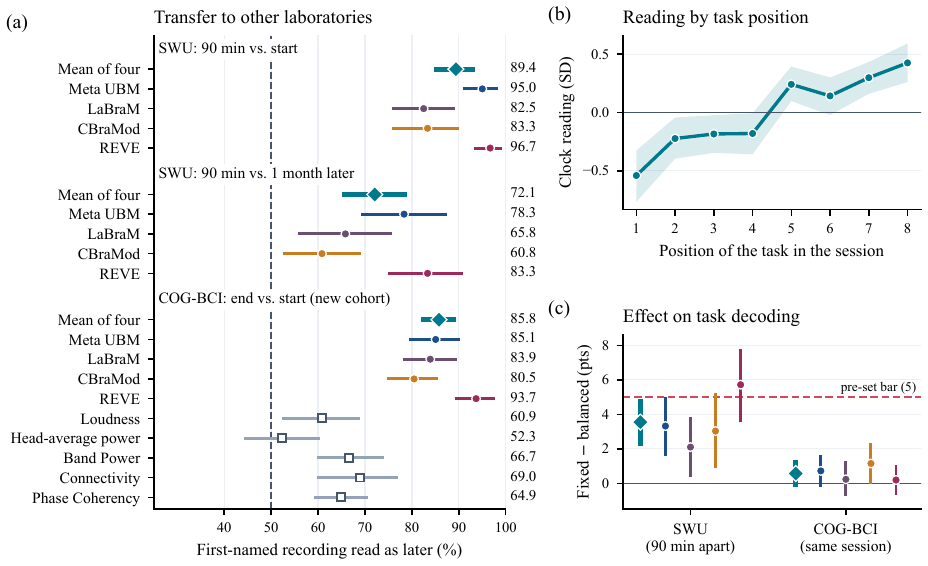}
  \caption{A within-visit clock learned in Dortmund and read in two other laboratories.
  (a) Share of within-person pairs in which the first-named recording is read as later (chance $50\%$, dashed), averaged over eye states; bars are 95\% participant-level bootstrap CIs. Squares are classical baselines on COG-BCI; head-average power is the FCz version.
  (b) Exploratory: mean clock reading of the 0/1/2-back and MATB recordings of COG-BCI by position in the session (1--8), averaged over four models, after removing task and session means.
  (c) Task-decoding accuracy with a fixed minus a balanced recording order in the training data. Colors as in (a).}
  \label{fig:clock}
\end{figure}

Section~\ref{sec:res_mech} showed that a 2-hour battery moves embeddings. Here we ask whether that shift is the same in people the direction has never seen, recorded with other equipment. On SWU, the frozen Dortmund direction read the 90-minute session as later than the first in $89.4\%$ of pairs ($[84.8, 93.5]$) and as later than the session one month afterwards in $72.1\%$ ($[64.8, 79.0]$; Figure~\ref{fig:clock}a). Equipment drift that grows with calendar time cannot produce both, because the 90-minute session would then have to read \emph{earlier} than the later one. The reset was partial: the one-month session still read later than the first in $60.2\%$. SWU had already been used in this study, so we treat it as a transfer test and not as a holdout.

COG-BCI was the confirmatory test, and the clock passed: $85.8\%$ ($[82.0, 89.4]$; $p=0.0005$ against 2{,}000 clocks refitted after randomly swapping \texttt{pre} and \texttt{post} per Dortmund participant), $24.9$ points above the best pre-set simple baseline ($[16.8, 33.2]$). Every model exceeded $80\%$ (REVE $93.7\%$, UBM $85.1\%$, LaBraM $83.9\%$, CBraMod $80.5\%$), while the per-electrode classical features reached $64.9$--$69.0\%$. The result was $88.7\%$ in participants 16--29, who are not in the pretraining list noted in Section~\ref{sec:cohorts}, and $80.0\%$ with the data left in their recorded reference. In exploratory checks it held after removing loudness ($82.0\%$) and with only frontal ($82.9\%$) or only posterior ($79.3\%$) electrodes; the start of one week's session read earlier than the end of the previous week's in $77.4\%$ of pairs, while consecutive session starts were at chance ($50.0\%$). The reading also rose with the position of a task inside the session (Figure~\ref{fig:clock}b; mean correlation $0.30$, $p=0.001$ against shuffled orders).

Two pre-set tests failed. First, the \emph{personal} part of the change did not replicate. In Dortmund, a participant's own 2-hour change resembled their change five years later more than a stranger's in $83.0\%$ of comparisons on channel-averaged UBM, but across weekly COG-BCI sessions the figure was $58.6\%$ ($[52.2, 65.0]$; bar $65\%$). One-minute recordings make this a weaker test than Dortmund's 3-minute blocks. Second, a fixed task order did not inflate task decoding by the 5 points we had set as material (Figure~\ref{fig:clock}c): the overstatement was $+3.6$ points on SWU ($[2.2, 4.9]$), where the two tasks of a pair came from sessions 90 minutes apart, and $+0.6$ points on COG-BCI ($[-0.2, 1.4]$), where they came from the same session. Training in one order and testing in the opposite one lowered SWU accuracy from $59.9\%$ to $53.8\%$. The clock is therefore real and shared, but in these two datasets its cost to subject-disjoint task benchmarks ranged from small to undetectable.
\section{Discussion}
\label{sec:discussion}

\paragraph{Session signatures and longitudinal identity.} Prior diagnostic studies showed that frozen EEG foundation models linearly separate participants within a single session \citep{lin2026identitytrap,tai2026stillleaking,deng2026deft,marty2026neurogpt}. Our longitudinal audit shows what happens once cap placement and session state change across visits: single-window accuracy drops by roughly half and open-set verification EER increases up to 40-fold. For clinical shortcut audits \citep{lin2026identitytrap}, confounding by session identity and confounding by stable biological identity are both problematic; for representation design, cross-session adaptation \citep{tao2026adapters}, and EEG authentication \citep{fallahi2026neuroshield}, however, distinguishing transient session variance from multi-year traits is essential. Single-session splits and synthetic artifact tests (where REVE ranked \#1 at 97--99\% while performing worst across real visits) do not reliably proxy cross-visit robustness.

\paragraph{Why the two representations complement each other.} Frozen patch-based foundation models and classical complex phase coherency capture partly distinct features. Foundation models share closely correlated per-person error profiles ($\rho=0.78$--$0.84$), excelling at local spatio-spectral waveform structure and eyes-open rest (where UBM exceeds phase coherency by $+7$ to $+21$ pts at $0.5$~Hz). Hann-windowed complex phase coherency instead captures global inter-electrode $\alpha/\beta$ phase relationships across all $\binom{C}{2}$ sensor pairs \citep{goldstein2026fingerprints}. Averaging their standardized scores with zero tuned weights therefore improves verification across all three cohorts, lowering 5-year Dortmund EER from $5.8$--$6.0\%$ to $3.7\%$ ($93.7\%$ Rank-1).

\paragraph{The clock as one component of session state.} Alpha rhythms are known to drift with time on task \citep{benwell2019alpha}, and block-recorded designs have been criticized because a decoder could exploit \emph{when} a snippet was recorded \citep{ravishankar2026handwriting}; within single recordings of one workload dataset, however, drift was barely classifiable \citep{zhang2026stew}. Our result adds that, on the scale of one to two hours, four independently pretrained encoders carry a before-versus-after direction that transfers to strangers, equipment, and protocols it was not fitted on. This helps explain why same-day matching can be harder than matched-state matching years apart (Section~\ref{sec:res_mech}). Two boundaries matter. The direction orders recordings of the \emph{same} person well, but separates start from end across \emph{different} people only modestly (exploratory AUC $0.67$ on COG-BCI). And ``later in the visit'' is all we can claim: time of day, tiredness, preceding tasks, and electrode settling are not separated by any of these designs.

\paragraph{Recommendations.} Because filter cutoffs ($+1.1$ to $+17.6$ pts across broadband models), referencing ($+8.1$ to $+21.1$ pts), and gallery sex composition (up to $20.1$ pts) substantially move cross-visit accuracy, future longitudinal EEG audits should: (1) lead cross-cohort comparisons with open-set EER alongside Rank-1/Rank-5 on subject-disjoint splits; (2) apply WCCN directly in ambient space rather than through a 100-D PCA bottleneck, and pair low-rank NAP with an unsupervised \texttt{pca20} baseline; (3) report both a matched $0.5$~Hz high-pass and model-published filters alongside CAR classical baselines; (4) test equal-size same-sex galleries before interpreting demographic gaps; (5) report when in the visit each recording was made and match it across visits; and (6) run per-person self-rank forensics (flagging anomalies such as \texttt{sub-005} and \texttt{sub-516}) alongside held-out visit-classification controls before attributing multi-year shifts to biology.

\paragraph{Privacy and limitations.} From a privacy standpoint, raw cross-visit linkage is substantially weaker than within-recording scores imply ($12$--$20\%$ EER), yet combining frozen public UBM weights with 20 nuisance directions from unrelated individuals and classical phase coherency lowers 5-year EER to $3.7\%$---reinforcing the out-of-scope warnings against individual re-identification in UBM's model card \citep{banville2026ubm}. Seven limitations bound our conclusions: (i) on Dortmund, a held-out linear probe separates Visit~1 from Visit~2 at up to $79.7\%$ vs.\ a $58.2\%$ empirical ($57.5\%$ Gaussian) scalar-aging ceiling, indicating that Dortmund's 5-year drift includes a substantial cohort-era, hardware, or protocol component beyond biological aging; (ii) all cohorts examine healthy adult resting-state EEG (plus three tasks in SWU), leaving clinical, sleep, pediatric, and ERP paradigms untested; (iii) holdout \texttt{ds007176} has modest sample size ($N=39$ multi-visit; $N=24$ complete \texttt{V0--V3}), leaving 7-to-21-month decay slopes underpowered; (iv) scalp EEG matching cannot separate cortical generators from stable cranial geometry or habitual muscle topography; (v) we evaluated frozen checkpoints (UBM v0.1 up to Base rather than unreleased Large), whereas longitudinal contrastive fine-tuning \citep{fallahi2025peers,fallahi2026neuroshield} could shift absolute ceilings; (vi) our $0.5$~Hz fairness sweep, \texttt{pca20} twin contrast, and fatigue/depth diagnostics were exploratory post-hoc analyses, and our pre-analysis protocol was timestamped locally rather than posted on a public registry prior to data download; and (vii) the clock was fitted in one laboratory and confirmed on 29 people, its COG-BCI rules were likewise hashed only locally, and its cause is unknown.
\section*{Statements}

\paragraph{Data and code.} All recordings are publicly accessible via OpenNeuro: Dortmund Vital Study (\href{https://doi.org/10.18112/openneuro.ds005385.v1.0.3}{\texttt{ds005385}}, v1.0.3, CC0), Southwest University (\href{https://doi.org/10.1038/s41597-022-01607-9}{\texttt{ds004148}}), and Henao Isaza et al.\ (\href{https://doi.org/10.18112/openneuro.ds007176.v1.0.2}{\texttt{ds007176}}, v1.0.2). COG-BCI is available from Zenodo (\href{https://doi.org/10.5281/zenodo.7413650}{\texttt{zenodo.7413650}}, version~4, CC-BY-4.0). Frozen pretrained checkpoints were obtained from public releases (Meta UBM v0.1, LaBraM, CBraMod, REVE). Full analysis code, per-participant result files, figure scripts, and the locally timestamped pre-analysis protocol are available in the project's \href{https://github.com/Ternary-Point-Holdings/eeg-longitudinal-identity}{GitHub repository}.

\paragraph{Ethics and competing interests.} This study performed secondary analyses exclusively on de-identified public EEG datasets acquired under institutional ethics approvals reported in the original descriptors \citep{getzmann2024dortmund,wang2022swu,henaoisaza2026ds007176,hinss2023cogbci}. The author conducted this work independently and declares no competing financial interests.

\paragraph{Use of AI tools.} Large language model assistants assisted with software engineering, code auditing, literature verification, figure scripting, and language editing. All experimental runs, statistical tests, bibliography records, and reported numbers were independently verified against logged JSON outputs and primary publication records by the author, who assumes full responsibility for the manuscript.
\setlength{\bibsep}{3pt plus 1pt}
\bibliographystyle{apalike}
\bibliography{references}

\begin{thebibliography}{}

\bibitem[Banville et~al., 2026a]{banville2026ubm}
Banville, H., d'Ascoli, S., Dahan, S., Gadonneix, J., Aristimunha, B., et~al.
  (2026a).
\newblock Universal brain model: A unified architecture to scale with human
  brain activity.
\newblock Meta FAIR Technical Report and Release
  (\url{https://github.com/facebookresearch/universal-brain}).
\newblock Senior author: Jean-R{\'e}mi King; v0.1 checkpoints
  (\texttt{facebook/universal-brain-\{tiny,small,base\}}) released December 9,
  2026.

\bibitem[Banville et~al., 2026b]{banville2026neuralbench}
Banville, H., d'Ascoli, S., Dahan, S., Rapin, J., Careil, M., Benchetrit, Y.,
  L{\'e}vy, J., Panchavati, S., Ratouchniak, A., Zhang, M., Cascardi, E.,
  Begany, K., Brooks, T., and King, J.-R. (2026b).
\newblock {NeuralBench}: A unifying framework to benchmark {NeuroAI} models.
\newblock {\em arXiv preprint arXiv:2605.08495}.

\bibitem[Benwell et~al., 2019]{benwell2019alpha}
Benwell, C. S.~Y., London, R.~E., Tagliabue, C.~F., Veniero, D., Gross, J.,
  Keitel, C., and Thut, G. (2019).
\newblock Frequency and power of human alpha oscillations drift systematically
  with time-on-task.
\newblock {\em NeuroImage}, 192:101--114.

\bibitem[Chen et~al., 2010]{chen2010oas}
Chen, Y., Wiesel, A., Eldar, Y.~C., and Hero, A.~O. (2010).
\newblock Shrinkage algorithms for {MMSE} covariance estimation.
\newblock {\em IEEE Transactions on Signal Processing}, 58(10):5016--5029.

\bibitem[da~Silva~Castanheira et~al., 2021]{dasilvacastanheira2021meg}
da~Silva~Castanheira, J., Orozco~Perez, H.~D., Misic, B., and Baillet, S.
  (2021).
\newblock Brief segments of neurophysiological activity enable individual
  differentiation.
\newblock {\em Nature Communications}, 12:5713.

\bibitem[Deng et~al., 2026]{deng2026deft}
Deng, Y., Jiang, M., Zhang, Z., Xiao, M., Wang, Y., Gong, P., Zhou, X., Ding,
  Y., Jia, Z., Guan, C., and Liu, C. (2026).
\newblock {DEFT}: Disentanglement-enhanced fine-tuning for {EEG} foundation
  models.
\newblock {\em arXiv preprint arXiv:2610.14497}.

\bibitem[Doddington et~al., 1998]{doddington1998zoo}
Doddington, G., Liggett, W., Martin, A., Przybocki, M., and Reynolds, D.~A.
  (1998).
\newblock Sheep, goats, lambs and wolves: A statistical analysis of speaker
  performance in the {NIST} 1998 speaker recognition evaluation.
\newblock In {\em Proceedings of the Fifth International Conference on Spoken
  Language Processing (ICSLP)}, pages 1351--1354.

\bibitem[El~Ouahidi et~al., 2025]{elouahidi2025reve}
El~Ouahidi, Y., Lys, J., Th{\"o}lke, P., Farrugia, N., Pasdeloup, B., Gripon,
  V., Jerbi, K., and Lioi, G. (2025).
\newblock {REVE}: A foundation model for {EEG} -- adapting to any setup with
  large-scale pretraining on 25,000 subjects.
\newblock In {\em Advances in Neural Information Processing Systems (NeurIPS)}.

\bibitem[Fallahi et~al., 2025]{fallahi2025peers}
Fallahi, M., Arias-Cabarcos, P., and Strufe, T. (2025).
\newblock Advancing brainwave-based biometrics: A large-scale, multi-session
  evaluation.
\newblock {\em arXiv preprint arXiv:2501.17866}.

\bibitem[Fallahi et~al., 2026]{fallahi2026neuroshield}
Fallahi, M., Arias-Cabarcos, P., and Strufe, T. (2026).
\newblock {NeuroShield}: A device-agnostic foundation model for {EEG}
  authentication.
\newblock {\em arXiv preprint arXiv:2606.20673}.

\bibitem[Gebregergis et~al., 2026]{gebregergis2026reliability}
Gebregergis, B.~T., Yhdego, H.~G., and Teklu, T. (2026).
\newblock Reliability and disease sensitivity are dissociable properties of
  {EEG} foundation-model representations.
\newblock {\em bioRxiv}.

\bibitem[Getzmann et~al., 2024]{getzmann2024dortmund}
Getzmann, S., Gajewski, P.~D., Schneider, D., and Wascher, E. (2024).
\newblock Resting-state {EEG} data before and after cognitive activity across
  the adult lifespan and a 5-year follow-up.
\newblock {\em Scientific Data}, 11:988.
\newblock OpenNeuro accession ds005385, v1.0.3.

\bibitem[Goldstein et~al., 2026]{goldstein2026fingerprints}
Goldstein, D., Deeb, A., Nassir, B., Sawaed, S., and Zaidenberg, N.~J. (2026).
\newblock Longitudinal persistence of {EEG} brain fingerprints: Phase and
  complex coherency geometry across sessions and functional states.
\newblock {\em bioRxiv}.

\bibitem[Hatch et~al., 2006]{hatch2006wccn}
Hatch, A.~O., Kajarekar, S.~S., and Stolcke, A. (2006).
\newblock Within-class covariance normalization for {SVM}-based speaker
  recognition.
\newblock In {\em Proceedings of Interspeech (ICSLP)}, pages 1471--1474.

\bibitem[Henao~Isaza et~al., 2026]{henaoisaza2026ds007176}
Henao~Isaza, V., Cadavid~Castro, V., Zapata~Saldarriaga, L.~M., Mantilla-Ramos,
  Y.-J., Suarez~Revelo, J.~X., Tob{\'o}n~Quintero, C.~A., and Ochoa~G{\'o}mez,
  J.~F. (2026).
\newblock Longitudinal test-retest reliability of quantitative {EEG} in healthy
  individuals using an automated preprocessing approach.
\newblock {\em Biomedical Signal Processing and Control}, page 109484.
\newblock OpenNeuro accession ds007176, v1.0.2.

\bibitem[Hinss et~al., 2023]{hinss2023cogbci}
Hinss, M.~F., Jahanpour, E.~S., Somon, B., Pluchon, L., Dehais, F., and Roy,
  R.~N. (2023).
\newblock Open multi-session and multi-task {EEG} cognitive dataset for passive
  brain-computer interface applications.
\newblock {\em Scientific Data}, 10:85.

\bibitem[Holm, 1979]{holm1979simple}
Holm, S. (1979).
\newblock A simple sequentially rejective multiple test procedure.
\newblock {\em Scandinavian Journal of Statistics}, 6(2):65--70.

\bibitem[Jiang et~al., 2024]{jiang2024labram}
Jiang, W.-B., Zhao, L.-M., and Lu, B.-L. (2024).
\newblock Large brain model for learning generic representations with
  tremendous {EEG} data in {BCI}.
\newblock In {\em Proceedings of the Twelfth International Conference on
  Learning Representations (ICLR)}.

\bibitem[Lin et~al., 2026]{lin2026identitytrap}
Lin, J.-Y., Wu, Y.~C., and Jung, T.-P. (2026).
\newblock The identity trap in {EEG} foundation models: A diagnostic audit.
\newblock {\em arXiv preprint arXiv:2606.06647}.

\bibitem[Maiorana and Campisi, 2018]{maiorana2018tifs}
Maiorana, E. and Campisi, P. (2018).
\newblock Longitudinal evaluation of {EEG}-based biometric recognition.
\newblock {\em IEEE Transactions on Information Forensics and Security},
  13(5):1123--1138.

\bibitem[Marty et~al., 2026]{marty2026neurogpt}
Marty, L., Pereira, M., Bellec, G., and Barbosa, J. (2026).
\newblock Self-supervised {EEG} pretraining amplifies individual differences in
  neural representations.
\newblock In {\em ICLR 2026 Workshop on Representational Alignment (Re-Align)}.

\bibitem[Maye-Lasserre et~al., 2026]{mayelasserre2026promises}
Maye-Lasserre, T., Nguyen, V.-T., and Simidjievski, N. (2026).
\newblock Promises \& perils of {EEG} foundation models: On the role of
  pretraining.
\newblock {\em arXiv preprint arXiv:2611.37346}.

\bibitem[Mu et~al., 2018]{mu2018allbutthetop}
Mu, J., Bhat, S., and Viswanath, P. (2018).
\newblock All-but-the-top: Simple and effective postprocessing for word
  representations.
\newblock In {\em Proceedings of the Sixth International Conference on Learning
  Representations (ICLR)}.

\bibitem[Park et~al., 2026]{park2026frontiers}
Park, Y.-J., Kwon, B.-J., Lee, H.-J., and Jeong, J.-H. (2026).
\newblock State sensitivity and five-year longitudinal stability of
  resting-state {EEG} biomarker candidates in healthy adults.
\newblock {\em Frontiers in Aging Neuroscience}, 18:1885392.

\bibitem[Phipson and Smyth, 2010]{phipson2010permutation}
Phipson, B. and Smyth, G.~K. (2010).
\newblock Permutation {P}-values should never be zero: Calculating exact
  {P}-values when permutations are randomly drawn.
\newblock {\em Statistical Applications in Genetics and Molecular Biology},
  9(1):Article 39.

\bibitem[Politanskaia et~al., 2026]{politanskaia2026cerebralcortex}
Politanskaia, P., Bywater, J., Finley, A.~J., Keage, H. A.~D., Kelley, N.~J.,
  McKeown, D.~J., Schinazi, V.~R., and Angus, D.~J. (2026).
\newblock Long-term reliability and stability of parameterized resting state
  {EEG}: Evidence from a five-year follow-up.
\newblock {\em Cerebral Cortex}, 36(7):bhag113.

\bibitem[Ravishankar et~al., 2026]{ravishankar2026handwriting}
Ravishankar, S., Ghosh, I., Zajzon, N., Fei, T., and de~Sa, V. (2026).
\newblock Handwriting decoding as a challenging motor task for {EEG} foundation
  models.
\newblock {\em arXiv preprint arXiv:2605.15698}.

\bibitem[Solomonoff et~al., 2005]{solomonoff2005nap}
Solomonoff, A., Campbell, W.~M., and Boardman, I. (2005).
\newblock Advances in channel compensation for {SVM} speaker recognition.
\newblock In {\em Proceedings of the IEEE International Conference on
  Acoustics, Speech, and Signal Processing (ICASSP)}, volume~1, pages 629--632.

\bibitem[Tai, 2026]{tai2026stillleaking}
Tai, J. (2026).
\newblock Pretrained, frozen, still leaking: Auditing cross-encoder attribute
  transfer in {EEG} foundation models.
\newblock {\em arXiv preprint arXiv:2606.09189}.

\bibitem[Tao and Chen, 2026]{tao2026adapters}
Tao, X. and Chen, K. (2026).
\newblock Do personal adapters carry over across sessions? {S}eparating
  personal from population gains when calibrating {EEG} foundation models for
  motor imagery.
\newblock {\em arXiv preprint arXiv:2609.34801}.

\bibitem[Wang et~al., 2025]{wang2025cbramod}
Wang, J., Zhao, S., Luo, Z., Zhou, Y., Jiang, H., Li, S., Li, T., and Pan, G.
  (2025).
\newblock {CBraMod}: A criss-cross brain foundation model for {EEG} decoding.
\newblock In {\em Proceedings of the Thirteenth International Conference on
  Learning Representations (ICLR)}.

\bibitem[Wang et~al., 2022]{wang2022swu}
Wang, Y., Duan, W., Dong, D., Ding, L., and Lei, X. (2022).
\newblock A test-retest resting, and cognitive state {EEG} dataset during
  multiple subject-driven states.
\newblock {\em Scientific Data}, 9:566.
\newblock OpenNeuro accession ds004148.

\bibitem[Zare, 2026]{zare2026negativecontrol}
Zare, M. (2026).
\newblock A negative-control protocol for clinical {EEG} foundation-model
  benchmarks: Dataset identity and external-cohort stress testing.
\newblock {\em arXiv preprint arXiv:2607.24519}.

\bibitem[Zhang et~al., 2026]{zhang2026stew}
Zhang, L., Kambhampati, R., Roy, S., Abdulla, A., and Bu, B. (2026).
\newblock Rest, identity, or artefact? {A}uditing what {EEG} workload
  classifiers learn on {STEW}.
\newblock {\em arXiv preprint arXiv:2612.40910}.

\bibitem[Zhang et~al., 2021]{zhang2021brainsci}
Zhang, Y., Li, M., Shen, H., and Hu, D. (2021).
\newblock On the specificity and permanence of electroencephalography
  functional connectivity.
\newblock {\em Brain Sciences}, 11(10):1266.

\end{thebibliography}
\clearpage
\appendix
\renewcommand{\thetable}{S\arabic{table}}
\renewcommand{\thefigure}{S\arabic{figure}}
\setcounter{table}{0}
\setcounter{figure}{0}

\section{Supplementary material}
\label{app:supp}

\subsection{Eyes-open results}
\label{app:eo}
Table~\ref{tab:supp_eo} repeats Table~\ref{tab:main_ladder} for the eyes-open recordings.

\begin{table}[!htb]
  \centering
  \caption{Longitudinal verification (EER) and identification (Rank-1) across all three cohorts (Eyes Open, EO). Mirrors Main Text Table~\ref{tab:main_ladder} for eyes-open resting-state recordings across Dortmund ($N=208$), SWU ($N=60$), and \texttt{ds007176} ($N=39$).}
  \label{tab:supp_eo}
  \small
  \resizebox{\textwidth}{!}{%
  \begin{tabular}{@{}l*{3}{rrrr}@{}}
    \toprule
    & \multicolumn{4}{c}{Dortmund EO (5 yr, $N=208$, $G=52$)}
    & \multicolumn{4}{c}{SWU EO (1 mo, $N=60$, $G=15$)}
    & \multicolumn{4}{c}{\texttt{ds007176} EO (7--21 mo, $N=39$)} \\
    \cmidrule(lr){2-5}\cmidrule(lr){6-9}\cmidrule(lr){10-13}
    Representation & WR & Plain (EER) & \texttt{pca20} & NAP (EER) & WR & Plain (EER) & \texttt{pca20} & NAP (EER) & WR & Plain (EER) & \texttt{pca20} & Fwd-NAP \\
    \midrule
    Meta UBM-Base (\texttt{\_pc}) & 99.8 & 68.2 (14.4) & 79.4 & 83.4 (6.5) & 100.0 & 66.3 (15.7) & 72.0 & 73.4 (12.2) & 100.0 & 73.3 (19.0) & 79.8 & 81.5 \\
    Meta UBM-Tiny (\texttt{\_pc}) & 99.6 & 63.5 (15.0) & 73.6 & 78.5 (7.9) & 100.0 & 58.2 (17.7) & 65.8 & 66.4 (15.2) & 100.0 & 63.5 (23.2) & 72.7 & 73.5 \\
    LaBraM-Base (\texttt{\_pc}, 0.1 Hz) & 98.7 & 57.1 (15.8) & 70.0 & 75.1 (9.0) & 100.0 & 53.8 (20.7) & 65.6 & 65.6 (16.0) & 98.0 & 50.3 (31.8) & 62.4 & 64.3 \\
    CBraMod (\texttt{\_pc}, 0.1 / 0.3 Hz) & 95.3 & 45.4 (20.4) & 56.5 & 65.2 (11.7) & 99.7 & 36.4 (29.0) & 45.0 & 47.8 (22.8) & 98.5 & 61.5 (23.9) & 69.4 & 73.1 \\
    REVE-Base (\texttt{\_pc}, pub. filt.) & 98.9 & 58.2 (16.1) & 64.4 & 64.0 (12.2) & 100.0 & 60.5 (18.3) & 62.6 & 63.4 (16.9) & 100.0 & 69.8 (21.1) & 73.3 & 76.2 \\
    Meta UBM-Base (\texttt{\_mean}) & 96.2 & 58.6 (17.4) & 64.4 & 77.0 (8.7) & 99.4 & 50.0 (22.3) & 57.7 & 66.2 (14.8) & 99.0 & 64.2 (22.4) & 70.9 & 75.6 \\
    UBM Random Twin (\texttt{\_pc}) & 52.6 & 19.1 (31.0) & 19.5 & 32.0 (21.6) & 66.3 & 22.5 (38.6) & 28.6 & 30.5 (30.4) & 66.5 & 34.4 (35.6) & 32.7 & 39.2 \\
    \midrule
    Band Power (CAR) & 87.7 & 48.3 (19.9) & 67.7 & 72.9 (10.8) & 94.9 & 51.4 (22.7) & 58.2 & 66.6 (16.8) & 92.3 & 63.5 (23.1) & 74.8 & 79.1 \\
    Multi-Band Connectivity (CAR) & 98.4 & 56.6 (17.8) & 75.4 & 77.5 (9.5) & 99.9 & 43.0 (28.6) & 62.3 & 60.7 (18.6) & 99.1 & 70.0 (21.8) & 77.5 & 79.4 \\
    Complex Phase Coherency (CAR) & 94.2 & 64.4 (13.3) & 73.9 & 78.3 (8.9) & 97.2 & 52.2 (22.5) & 60.2 & 60.0 (19.8) & 92.5 & 74.0 (19.0) & 76.2 & 78.4 \\
    \midrule
    50/50 Score Fusion (UBM + Phase) & -- & \textbf{78.8 (9.7)} & \textbf{87.5} & \textbf{89.7 (5.2)} & -- & \textbf{70.1 (14.1)} & \textbf{76.7} & \textbf{78.2 (11.6)} & -- & \textbf{84.8 (13.9)} & \textbf{88.3} & \textbf{89.1} \\
    \bottomrule
  \end{tabular}%
  }
\end{table}

\subsection{High-pass cutoff sweep}
\label{app:hp05}
Table~\ref{tab:supp_hp05} gives cross-visit Rank-1 before and after raising the high-pass cutoff from 0.1 to 0.5~Hz.

\begin{table}[!htb]
  \centering
  \caption{Exploratory $0.1 \rightarrow 0.5$~Hz high-pass fairness sweep across all three cohorts and both eye states. Calibrated cross-visit Rank-1 (\%) is shown before $\rightarrow$ after raising the high-pass cutoff (20-D same-day NAP on Dortmund/SWU; \texttt{pca20} on \texttt{ds007176}). Every broadband method gains accuracy ($+0.4$ to $+7.4$ pts); 8--30~Hz Phase Coherency serves as an exact $0.0$ negative control.}
  \label{tab:supp_hp05}
  \small
  \resizebox{\textwidth}{!}{%
  \begin{tabular}{@{}lcccccc@{}}
    \toprule
    Representation & Dortmund EC & Dortmund EO & SWU EC & SWU EO & \texttt{ds007176} EC & \texttt{ds007176} EO \\
    \midrule
    Meta UBM-Base (\texttt{\_pc}) & $87.5 \rightarrow 89.0$ ($+1.5$) & $83.4 \rightarrow 85.4$ ($+2.0$) & $77.5 \rightarrow 81.6$ ($+4.0$) & $73.4 \rightarrow 80.8$ ($+7.4$) & $79.7 \rightarrow 80.8$ ($+1.1$) & $79.8 \rightarrow 82.7$ ($+3.0$) \\
    LaBraM-Base (\texttt{\_pc})   & $80.8 \rightarrow 83.7$ ($+2.9$) & $75.1 \rightarrow 77.9$ ($+2.9$) & $73.9 \rightarrow 80.9$ ($+7.0$) & $65.6 \rightarrow 72.7$ ($+7.1$) & $66.9 \rightarrow 68.9$ ($+2.1$) & $62.4 \rightarrow 64.0$ ($+1.6$) \\
    Band Power (CAR)              & $81.2 \rightarrow 84.3$ ($+3.0$) & $72.9 \rightarrow 74.4$ ($+1.5$) & $68.8 \rightarrow 71.7$ ($+2.9$) & $66.6 \rightarrow 67.1$ ($+0.5$) & $73.9 \rightarrow 77.7$ ($+3.8$) & $74.8 \rightarrow 76.2$ ($+1.4$) \\
    Connectivity (CAR)            & $85.0 \rightarrow 86.1$ ($+1.1$) & $77.5 \rightarrow 78.9$ ($+1.4$) & $74.0 \rightarrow 76.1$ ($+2.1$) & $60.7 \rightarrow 62.0$ ($+1.3$) & $80.3 \rightarrow 81.3$ ($+1.0$) & $77.5 \rightarrow 78.0$ ($+0.4$) \\
    Phase Coherency (8--30 Hz)    & $88.4 \rightarrow 88.4$ ($0.0$)  & $78.3 \rightarrow 78.3$ ($0.0$)  & $80.2 \rightarrow 80.2$ ($0.0$)  & $60.0 \rightarrow 60.0$ ($0.0$)  & $76.7 \rightarrow 76.7$ ($0.0$)  & $76.2 \rightarrow 76.2$ ($0.0$)  \\
    \bottomrule
  \end{tabular}%
  }
\end{table}

\subsection{Group-level decoding}
\label{app:downstream}
Table~\ref{tab:supp_downstream} gives the group-level decoding results behind Figure~\ref{fig:mech}c.

\begin{table}[!htb]
  \centering
  \caption{Group-level longitudinal decoding across 5 years (Dortmund) and 1 month (SWU). Linear ridge/logistic probes trained on Session~1 are evaluated on held-out subjects at Session~1 (Same) and on the later visit (Later). Foundation models lead all four group tasks with negligible cross-visit loss.}
  \label{tab:supp_downstream}
  \small
  \resizebox{\textwidth}{!}{%
  \begin{tabular}{@{}lcccccccc@{}}
    \toprule
    & \multicolumn{2}{c}{Sex (Dortmund AUC)} & \multicolumn{3}{c}{Age (Dortmund $r$ / MAE yr)} & \multicolumn{2}{c}{Eyes (Dortmund \%)} & 5-way task (SWU \%) \\
    \cmidrule(lr){2-3}\cmidrule(lr){4-6}\cmidrule(lr){7-8}\cmidrule(lr){9-9}
    Representation & Same & 5 yr Later & Same $r$ & 5 yr $r$ & 5 yr MAE & Same & 5 yr Later & Same / 1 mo Later \\
    \midrule
    Meta UBM-Base (\texttt{\_pc})   & 0.879 & 0.887 & 0.616 & \textbf{0.657} & \textbf{8.9} & 92.2 & 93.0 & \textbf{53.7} / \textbf{48.1} \\
    Meta UBM-Base (\texttt{\_mean}) & 0.845 & 0.868 & 0.595 & 0.626 & 9.2 & 92.1 & \textbf{94.7} & 50.8 / 46.2 \\
    REVE-Base (CAR, \texttt{\_pc})  & \textbf{0.899} & \textbf{0.912} & 0.490 & 0.510 & 10.6 & 88.9 & 91.2 & 49.6 / 43.7\textsuperscript{a} \\
    LaBraM-Base (\texttt{\_pc})     & 0.865 & 0.814 & 0.575 & 0.562 & 9.9 & 89.5 & 90.7 & 49.2 / 46.6 \\
    CBraMod (\texttt{\_pc})         & 0.831 & 0.807 & 0.608 & 0.603 & 9.3 & 88.5 & 91.4 & 49.3 / 45.9 \\
    \midrule
    Connectivity (CAR)              & 0.847 & 0.819 & 0.524 & 0.566 & 9.9 & 90.1 & 89.3 & 49.3 / 45.0 \\
    Connectivity (FCz)              & 0.847 & 0.810 & 0.556 & 0.597 & 9.3 & 89.4 & 89.5 & 47.7 / 42.8 \\
    Band Power (CAR)                & 0.740 & 0.728 & 0.498 & 0.491 & 10.2 & 89.1 & 90.1 & 48.8 / 44.3 \\
    Phase Coherency (CAR)           & 0.799 & 0.746 & 0.539 & 0.532 & 10.3 & 87.2 & 84.8 & 43.9 / 39.9 \\
    \bottomrule
  \end{tabular}%
  }
  \tabnote{\textsuperscript{a}SWU 5-way task row shows native-reference REVE (\texttt{reve\_pretrained\_perchannel}).}
\end{table}

\subsection{Pre-specification chronology and deviations}
\label{app:prereg}

The holdout analysis on \texttt{ds007176} followed four strictly ordered steps: (1) inspection of public BIDS text metadata only (\texttt{participants.tsv}, \texttt{README.md}, \texttt{dataset\_description.json}, \texttt{*\_eeg.json}, \texttt{*\_channels.tsv}, \texttt{*\_scans.tsv}, and \texttt{.vhdr} headers via \texttt{inspect\_ds007176.py}; no EEG signal files downloaded and \texttt{derivatives/} unopened); (2) editing \texttt{PRE\_REGISTRATION.md} to incorporate metadata-verified sample sizes (24 participants with complete \texttt{V0--V3} vs.\ $\ge 35$ initially hoped, and absence of same-day repeats); (3) freezing and locally hashing \texttt{PRE\_REGISTRATION.md} on 10~December~2026 at 06:35~UTC (SHA-256 \nolinkurl{0ae64a7b3271ac2e029fad6fd890a492fe6cbcf8e2486d185af8ba272d164678}, stored locally in \texttt{logs/v3\_prereg\_hash.txt}; not publicly posted on an external registry prior to data download); and (4) downloading and analyzing the \texttt{ds007176} EEG files. Two execution notes apply: (a) an initial analysis worker timed out after $\sim$25\% of feature rows and was refactored into four parallel sub-jobs with zero algorithmic changes, reproducing all 43 initially logged plain rows identically; and (b) the $0.1 \rightarrow 0.5$~Hz fairness sweep on UBM, LaBraM, and classical features, the ambient-space WCCN controls on \texttt{ds007176}, the fusion EER table, and the post-hoc exploratory analyses in Figure~\ref{fig:emergent} and Section~\ref{app:exp} were added outside the pre-specified confirmatory family.

\subsection{Within-visit clock: rules, outcomes, and deviations}
\label{app:clock}
Table~\ref{tab:clock} lists every pre-set test and its outcome.

\begin{table}[!htb]
  \centering
  \caption{All pre-set COG-BCI clock tests and their outcomes. Values are percentages or percentage points with 95\% participant-level bootstrap CIs. Rules were fixed before any COG-BCI EEG was downloaded; no threshold was changed.}
  \label{tab:clock}
  \small
  \resizebox{\textwidth}{!}{%
  \begin{tabular}{@{}lllll@{}}
    \toprule
    Test & Data & Result & Rule to pass & Verdict \\
    \midrule
    Shared clock: end read later than start & COG-BCI ($N=29$) & $85.8$ $[82.0, 89.4]$ & $\ge 65$, lower limit $> 55$, & pass \\
    \quad lead over best of three simple baselines & & $+24.9$ $[16.8, 33.2]$ & \quad and lead $\ge 5$ & \\
    Personal change: own vs.\ strangers' change & COG-BCI ($N=29$) & $58.6$ $[52.2, 65.0]$ & $\ge 65$, lower limit $> 55$ & fail \\
    Benchmark inflation: fixed minus balanced order & SWU ($N=60$) & $+3.6$ $[2.2, 4.9]$ & $\ge 5$ in \emph{both}, lower limits $> 0$; & fail \\
    \quad same, order inside one session & COG-BCI ($N=29$) & $+0.6$ $[-0.2, 1.4]$ & \quad fail if $< 2$ in either & \\
    \bottomrule
  \end{tabular}%
  }
\end{table}

\paragraph{Order of events.} The SWU transfer followed a written specification fixed before its computation. The COG-BCI rules were hashed locally on 27~December~2026 at 04:38~UTC (SHA-256 \nolinkurl{7c4d7bb355eae75cd19e6cbda0ce491e75f624961665d8c9848a6528add144f2}), when only its documentation, questionnaires, task-order notebook, and file listing had been read. One amendment followed after reading file headers and before computing any COG-BCI feature: because COG-BCI stores FCz as an ordinary electrode, FCz was subtracted from all electrodes to match the FCz reference of Dortmund and SWU. The SWU half of the inflation test had been run by then and does not use this step.

\paragraph{Further controls on SWU.} Averaged over both comparisons, the pretrained clock scored $80.7\%$ ($[76.0, 85.2]$), the per-electrode classical features $54.0\%$, and loudness $64.6\%$. Head-averaged band power, found after seeing the result, reached $67.9\%$, so the fairer margin there is about 13 points. The random-weight twins were \emph{not} at chance ($65.6\%$); the trained versions of the same two models were $14.8$ points better ($[9.6, 20.0]$). Raising the high-pass to $0.5$~Hz left $77.1\%$ (UBM and LaBraM; $80.4\%$ without it), which argues against slow electrode drift as the main source.

\paragraph{Task pairs and deviations.} Task pairs were memory, music, and arithmetic on SWU, and the six load contrasts within the 0/1/2-back and MATB tasks on COG-BCI. The rules promised all 28 COG-BCI task pairs as a secondary report; we did not download the vigilance and flanker tasks and report the 15 available pairs ($+0.2$ points, $[-0.1, 0.6]$). Random-weight twins could not be scored in the COG-BCI clock test because their random initialization could not be reproduced on the local PyTorch version. Before any COG-BCI result, the local pipeline reproduced stored SWU features of all four pretrained models and all classical baselines for one recording (cosine $1.000$).

\subsection{Exploratory diagnostics}
\label{app:exp}

\begin{figure}[!htb]
  \centering
  \includegraphics[width=\textwidth]{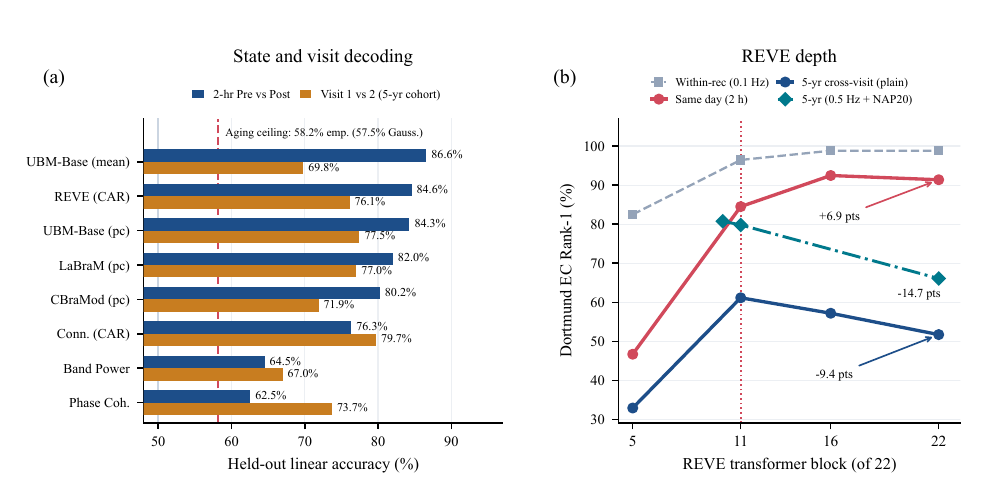}
  \caption{Supplementary Dortmund cohort-shift and exploratory REVE depth diagnostics.
  (a) Held-out stranger linear decoding on Dortmund EC for 2-hour \texttt{pre} vs.\ \texttt{post} cognitive state (blue) and Visit~1 vs.\ Visit~2 cohort-era shift (ochre), compared against the $58.2\%$ empirical ($57.5\%$ Gaussian) Bayes ceiling for scalar chronological aging.
  (b) Exploratory REVE per-channel depth profile on Dortmund EC (\texttt{L05}--\texttt{L22}): same-day 2-hour accuracy increases $+6.9$ pts from block~11 to block~22 while 5-year cross-visit accuracy declines $-9.4$ pts plain ($-14.7$ pts at $0.5$~Hz + NAP20). Because pre-specified H8 did not confirm on \texttt{ds007176}, this pattern is reported strictly as a Dortmund-specific exploratory observation.}
  \label{fig:supp_diag}
\end{figure}

\paragraph{Dortmund visit shift and REVE depth.} Figure~\ref{fig:supp_diag}a details the held-out linear state and visit classifiers referenced in Section~\ref{sec:cohorts} and Section~\ref{sec:res_mech}. On Dortmund EC, 2-hour \texttt{pre} vs.\ \texttt{post} state decoding reached $86.6\%$ on UBM-Base (\texttt{\_mean}), $84.6\%$ on REVE (CAR), $82.0\%$ on LaBraM, and $80.2\%$ on CBraMod, versus $64.5\%$ on Band Power and $62.5\%$ on Phase Coherency; Visit~1 vs.\ Visit~2 separability reached $79.7\%$ (Connectivity CAR) and $77.5\%$ (UBM-Base \texttt{\_pc}) against the $58.2\%$ empirical ($57.5\%$ Gaussian) aging ceiling. Figure~\ref{fig:supp_diag}b shows REVE's exploratory depth divergence on Dortmund EC: from block~11 to block~22, within-recording ($96.5\% \rightarrow 98.8\%$) and same-day ($84.5\% \rightarrow 91.4\%$) matching rose while 5-year cross-visit matching declined ($61.1\% \rightarrow 51.7\%$ plain; $80.8\% \rightarrow 66.1\%$ at $0.5$~Hz + NAP20; SWU $0.5$~Hz NAP: $75.8\% \rightarrow 64.5\%$). On \texttt{ds007176}, pre-specified plain H8 failed ($-0.7$ pts, $p=0.90$), though an exploratory post-hoc \texttt{pca20} check showed block~11 at $74.4\%$ vs.\ final layer $69.8\%$ ($+4.6$ pts, $p=0.020$).

\paragraph{Perturbations, loud recordings, and sex differences.} On Dortmund EC synthetic perturbations (Figure~\ref{fig:hygiene}b), REVE ranked first against injected reference noise ($97.4\%$), three dead channels ($99.0\%$), and combined artifacts ($99.3\%$), confirming that within-recording perturbation robustness does not track real cross-visit stability. Dropping the 29 highest-amplitude Dortmund recordings in a matched gallery-44 control left calibrated UBM unchanged ($88.5\%$ vs.\ $88.5\%$ EC). Finally, decomposing Dortmund EO equal-size same-sex galleries showed that REVE's and Connectivity's residual male advantages reflected lower female 5-year genuine self-similarity ($0.178$ F vs.\ $0.260$ M on REVE EO; Connectivity EO $0.289$ vs.\ $0.398$) rather than higher female-to-female impostor similarity ($0.158$ vs.\ $0.169$ on REVE EO; $4.5\times$ narrower margin $+0.020$ vs.\ $+0.091$). Although male Dortmund recordings exhibited higher median microvolt amplitude ($22.4$ vs.\ $18.3\,\mu\text{V}$, Mann--Whitney $p=0.0011$), amplitude did not correlate with accuracy within either sex ($\rho=-0.02$ to $-0.04$).

\end{document}